\documentclass{article}
\usepackage{iclr2027_conference,times}
\usepackage{amsmath,amsfonts,bm}

\def\eqref#1{Eq.~\ref{#1}}

\def\1{\bm{1}}

\DeclareMathAlphabet{\mathsfit}{\encodingdefault}{\sfdefault}{m}{sl}
\SetMathAlphabet{\mathsfit}{bold}{\encodingdefault}{\sfdefault}{bx}{n}

\usepackage{float}
\usepackage{wrapfig}
\usepackage{hyperref}
\usepackage{url}
\usepackage{graphicx}
\usepackage{booktabs}
\usepackage{array}
\usepackage{multirow}
\usepackage{amssymb}
\usepackage{placeins}
\iclrfinalcopy
\title{DriveReGen: Generating Driving Scenes \\ as Gaussians in Reconstruction Space}
\author{
\textbf{Yiyuan Liang}$^{1,2}$
\And
\textbf{Changxin Gao}$^{1,2}{}^{*}$
\And
\textbf{Nong Sang}$^{1,2}$
\And
\textbf{Yang Xiao}$^{1}$
\AND
\hspace{0.25em}\textbf{Honglin Li}$^{3}$
\And
\textbf{Tao Chen}$^{3}$
\And
\textbf{Zhennan Wu}$^{1,3}{}^{\dagger}$
\ANDaffil
\normalfont
$^{1}$School of Artificial Intelligence and Automation,\\
Huazhong University of Science and Technology, Wuhan 430074, China\\
$^{2}$National Key Laboratory of Multispectral Information Intelligent Processing Technology,\\
Huazhong University of Science and Technology, Wuhan 430074, China\\
$^{3}$Dongfeng Motor Corporation Research \& Development Institute, Wuhan 430058, China\\
\texttt{\{yvanliang,cgao,nsang,Yang\_Xiao\}@hust.edu.cn}\\
\texttt{\{lihongl,chentao\}@dfmc.com.cn, swwzn714@gmail.com}
}
\begin{document}
\maketitle
\begingroup
\renewcommand{\thefootnote}{\fnsymbol{footnote}}
\footnotetext[1]{Corresponding author.\quad $^{\dagger}$ Project lead.}
{\renewcommand{\thefootnote}{}\footnotetext{Project page: \url{https://yvanliang.github.io/DriveReGen/}}}
\endgroup
\begin{figure}[H]
  \centering
  \includegraphics[width=0.979\linewidth]{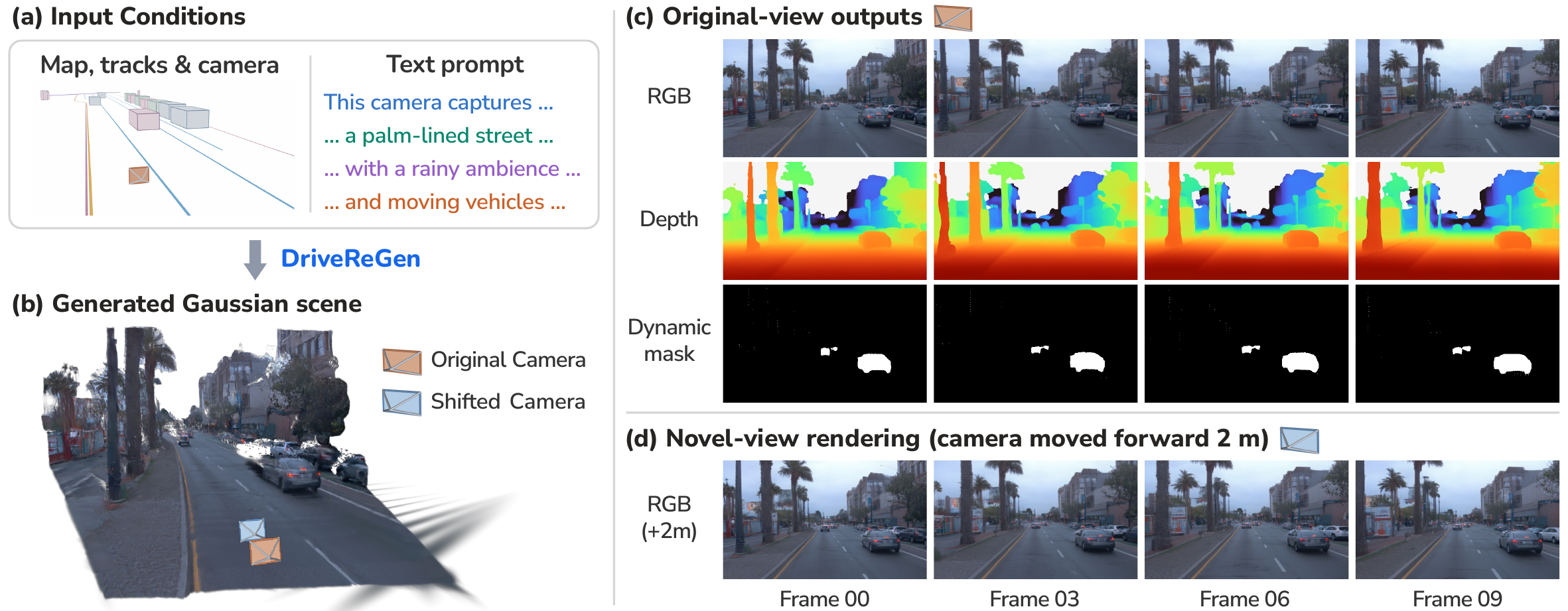}
  \caption{Given the input conditions, DriveReGen generates dynamic driving scenes as Gaussians within the reconstruction space of a feed-forward model. We show RGB renderings, depth, and dynamic masks across frames, together with novel views rendered from the same scene after moving the camera forward by 2\,m. The actor tracks and Gaussian scene on the left are shown at frame 0.}
  \label{fig:teaser}
\end{figure}
\begin{abstract}
Collecting real driving data is costly. Video models offer an alternative by generating driving scenes from text and layouts, yet they control these layouts only in 2D space and cannot ensure consistent geometry across frames and views. Recent methods generate Gaussian scenes from generated videos or video latents, but the reconstructed geometry may not fully match the generated appearance. General-scene methods instead generate in feed-forward reconstruction state space to jointly model geometry and appearance. However, metric driving layouts require scene-specific scale and decoder FOVs. We introduce DriveReGen, which generates driving scenes in reconstruction space with scene-specific scale and decoder fields of view for metric layout conditioning. Our two-stage layout control first aligns content with projected HD maps and actor tracks, then uses decoded calibration to encode metric layouts as reconstruction rays and depths. To directly constrain decoded outputs, Hierarchical Decoding Supervision (HDS) backpropagates feature, geometry, and image errors through frozen decoding. Given text, calibrated cameras, and layouts, DriveReGen generates 3D Gaussians without target images or LiDAR. On Waymo, DriveReGen reduces FVD by $58.0\%$ and improves lane F1 by $3.77$ percentage points over InfiniCube. With physical-camera export, its road/actor LiDAR AbsRel is $17.0\%$ lower than InfiniCube.

\end{abstract}
\section{Introduction}

Autonomous driving relies on diverse training data, but collecting real data is costly. Video diffusion models~\citep{drivedreamer2,drivingdiffusion} offer an alternative by generating driving videos from text, with HD maps and actor tracks defining the scene layout. These layouts are projected into camera views to specify where map elements and actors should appear in each image. However, matching these 2D projections does not ensure consistent 3D geometry across frames and views.

Due to the benefit of explicit 3D modeling, recent work~\citep{drivegen3d,worldsplat,cvdstorm} builds Gaussian driving scenes from generated videos or video latents. These representations capture visual detail in camera views, while Gaussian reconstruction recovers a shared 3D scene. Other methods~\citep{infinicube,xscene} first generate coarse voxels or occupancy grids, project them to guide video generation, and reconstruct Gaussians from the grids and videos. However, the reconstructed geometry may not fully match the appearance in those videos.

\begin{figure}[!t]
  \centering
  \includegraphics[width=0.95\linewidth]{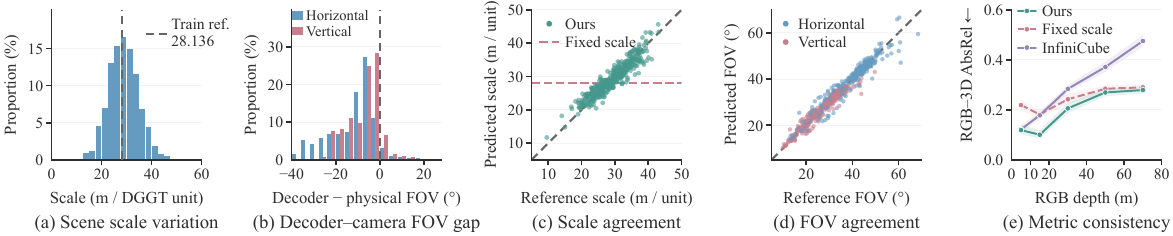}
  \caption{Scene calibration and metric RGB--3D consistency. \textbf{(a, b)} Metres per DGGT unit vary across training scenes, and decoder FOVs differ from physical-camera FOVs. \textbf{(c, d)} Generated scales and FOVs closely match their LiDAR-calibrated and DGGT-predicted references from real videos; dashed diagonals indicate exact agreement. \textbf{(e)} AbsRel compares Gaussian depth with metric pseudo-depth from each method's rendered RGB, binned in metres. Generated scale improves agreement over a fixed training scale, and DriveReGen outperforms InfiniCube in most depth ranges.}
  \label{fig:calibration_evidence}
\end{figure}

To jointly model geometry and appearance, general-scene methods~\citep{oneworld} instead generate Gaussian scenes in the state space of feed-forward reconstruction models. For driving scenes, we use DGGT~\citep{dggt} as the reconstruction backbone and reuse its pretrained decoder heads to decode generated states into Gaussian scenes. However, metric layouts used to control scene placement must be expressed in the decoder's coordinate system. Metres per DGGT unit vary across scenes, and Gaussian decoder fields of view (FOVs) differ from those of physical cameras (Fig.~\ref{fig:calibration_evidence}(a, b)). Thus, depths and camera translations need scene-specific scale, while positions need decoder FOVs. These quantities depend on the generated scene, so they cannot be fixed inputs.

To this end, we introduce DriveReGen, which jointly generates a driving scene and its calibration. This calibration comprises scene-specific scale and decoder FOVs that map metric layouts into the frozen decoder. Shared attention jointly denoises scene, sky, and calibration tokens, letting the calibration decoder read the scene state and provide scale and FOVs for metric layout conditioning. As layout projections need no calibration while metric depths and sizes do, we separate conditioning into two stages. The first uses known cameras to project HD maps and actor tracks, requiring no calibration and guiding shared attention. After calibration is predicted, the second uses its scale and FOVs to express metric layouts as reconstruction rays and depths, guiding 3D placement and object size. The resulting latents are decoded into Gaussians for rendering, but latent-space objectives alone do not directly constrain these outputs. We therefore train the generator with HDS, backpropagating feature, geometry, and image errors through the frozen decoding path.

Given text, calibrated requested cameras, HD maps, and actor tracks, DriveReGen outputs 3D Gaussian scenes, depth maps, and dynamic maps. Inference requires neither target-scene images nor LiDAR. On Waymo, DriveReGen reduces FVD by $58.0\%$ and increases lane F1 by $3.77$ percentage points over InfiniCube. Physical-camera tests show better map alignment at $2$\,m and $4$\,m offsets and $17.0\%$ lower original-view road/actor LiDAR AbsRel (Tab.~\ref{tab:lidar_road_depth}). Our main contributions are:

(1) We show that metric layout control in reconstruction space requires scene-specific scale and decoder FOVs, and propose DriveReGen to generate them jointly with 3D Gaussian driving scenes. This calibration improves depth consistency and layout alignment over fixed constants.

(2) We introduce two-stage layout control at each flow step. Projected layouts guide generation before the calibration is predicted; the predicted scale and decoder FOVs then express metric layouts as per-view rays and depths, improving layout alignment.

(3) We train the generator with Hierarchical Decoding Supervision (HDS), backpropagating feature, geometry, and image errors through frozen decoding. Ablation studies on Waymo show that HDS improves rendered video quality and layout alignment without extra inference cost.

\section{Related Work}

\subsection{Reconstruction States for Generation}

Feed-forward reconstruction models~\citep{dust3r,vggt,pi3} recover geometry and camera parameters without per-scene optimization. Recent work~\citep{gen3r,vggtworld,oneworld} generates in geometry foundation model features or token spaces, making reconstruction states an alternative to image latents. Some driving-scene models use calibrated poses or metric depth to reconstruct metric-scale scenes~\citep{recondrive,evolsplat4d,instantnurec,pointforward}. However, their Gaussian decoders need observation-aligned queries or extra features beyond the backbone latent, so the latent alone cannot run the original decoder without target-scene RGB. We thus choose DGGT as our reconstruction backbone and reuse its pretrained encoder and decoding heads to decode generated reconstruction states directly into Gaussian scenes.

\subsection{Driving Scene Generation with 3D Gaussians}

General-domain methods decode 3D/4D Gaussians from generated RGB-D or video latents~\citep{prometheus,diff4splat}; some also generate camera trajectories or use rendering-guided sampling~\citep{splatflow,freerangegaussians}. For geometric supervision, \citet{geometryforcing} align video and geometry features, while \citet{pixworld} use reconstruction and rendering losses but require target views. For scale, \citet{prometheus} use scale-invariant depth and \citet{director3d} normalize camera trajectories, but neither method generates metric scale. Metric generation has been studied in indoor scene synthesis~\citep{guidedscenegen} and unbounded world models~\citep{worldflow3d}, while reconstruction from unposed images without metric inputs remains scale-ambiguous for driving scenes. DriveReGen uses scene-specific metric scale and decoder FOVs to encode metric layouts as per-view ray and depth cues that guide scene generation through the frozen decoder.

Driving scene generation uses multi-view videos~\citep{magicdrive3d} and voxel or occupancy representations~\citep{infinicube,xscene,omninwm}. WorldSplat~\citep{worldsplat} and CVD-STORM~\citep{cvdstorm} decode Gaussians from view-aligned latents, whereas ScenDi~\citep{scendi} uses voxel latents. In these Gaussian pipelines, reconstruction and rendering losses train tokenizers or Gaussian decoders, while latent objectives alone train the generators. \citet{lsd3d} apply such losses directly to splats but require thousands of steps per scene. DriveReGen trains the generator with feature, geometry, and image losses computed after decoding.

Another line starts from target-scene images. Observation-conditioned methods~\citep{phigenesis,dreamdrive,freegen,drivedreamer4d,recondreamer,drivex,horizonforge,simsplat,driveeditor,scenedirector} reconstruct, extrapolate, or edit the scene rather than generate new ones. \citet{envision4d} backpropagate rendering losses through Gaussians to a feed-forward 4D predictor, but condition on observations of the scene they extrapolate. DriveReGen generates 3D scenes without target-scene observations or per-scene fitting at inference.

\section{Methods}
\label{sec:methods}

\subsection{Preliminaries}
\label{sec:prelim}

We first define the reconstruction state that DriveReGen generates, isolate the scale and field-of-view variables it does not expose, and state the resulting generation task over scene, sky and calibration.

\textbf{Feed-forward reconstruction.} DGGT~\citep{dggt} maps unposed images $\{I_i\}_{i=1}^{N}$ to a dynamic driving scene in one pass, taking the first camera as the world frame. Per frame it predicts extrinsics $[\mathbf{R}_i\mid\boldsymbol{\tau}_i]$ and fields of view $\phi_{x,i},\phi_{y,i}$ parameterizing $\mathbf{K}_i$, a depth map $d_i$, a dynamic probability $m_i$, and pixel-aligned Gaussian attributes $\mathbf{a}_i$~\citep{3dgs} of colour, opacity, three axis scales $\boldsymbol{\sigma}$ of geometric mean $\bar\sigma=(\prod_{j}\sigma_{j})^{1/3}$, and rotation. Its sky module renders backgrounds.

\textbf{Reconstruction state.} Its aggregator turns each image into $P$ patch tokens, of which the dense heads read levels $\Lambda=\{4,11,17,23\}$ of width $3C$ with $C=1024$: a $C$-wide DINO part $\mathbf{D}^{\ell}_i$, and a $2C$-wide attention part $\mathbf{A}^{\ell}_i$ holding within-frame and cross-frame streams. The reconstruction state $\mathcal{F}=\{\mathbf{J}^{\ell}_i\}_{i,\ell}$, with $\mathbf{J}^{\ell}_i=[\mathbf{D}^{\ell}_i;\mathbf{A}^{\ell}_i]$, holds $4\times3C=12{,}288$ values per patch, and the heads decode:
\begin{equation}
\begin{aligned}
d_i&=\mathcal{H}_{\mathrm{depth}}\big(\{\mathbf{A}^{\ell}_i\}_{\ell\in\Lambda}\big), &
\mathbf{a}_i&=\mathcal{H}_{\mathrm{gs}}\big(\{\mathbf{J}^{\ell}_i\}_{\ell\in\Lambda}\big),\\
m_i&=\mathcal{H}_{\mathrm{dyn}}\big(\{\mathbf{D}^{\ell}_i\}_{\ell\in\Lambda}\big), &
\boldsymbol{\mu}_{i,p}&=\mathbf{R}_i^{\top}\big(d_{i,p}\mathbf{K}_i^{-1}\bar{\mathbf{p}}-\boldsymbol{\tau}_i\big),
\end{aligned}
\label{eq:state}
\end{equation}
with $\bar{\mathbf{p}}$ the homogeneous coordinate of pixel $p$. The head outputs are indexed by frame and pixel rather than by a 3D grid, are differentiable in $\mathcal{F}$, and are decoded from it without images. The camera head instead reads a separate camera token, so $\mathcal{F}$ itself carries no explicit camera parameterization.

\textbf{Scale and field of view.} The frozen heads decode geometry from $\mathcal{F}$, which lacks the calibration needed to align it with requested cameras and metric layouts. Metric scale is ambiguous: for $\lambda>0$, scaling the scene and camera centres $\mathbf{O}_i$ alters neither the projection nor the size-to-depth ratio $\rho$,
\begin{equation}
\pi\big(\mathbf{K}_i\mathbf{R}_i(\lambda\mathbf{X}-\lambda\mathbf{O}_i)\big)
=\pi\big(\mathbf{K}_i\mathbf{R}_i(\mathbf{X}-\mathbf{O}_i)\big),
\qquad
\rho_{i,p}=\frac{\bar\sigma_{i,p}}{d_{i,p}}=\frac{\lambda\bar\sigma_{i,p}}{\lambda d_{i,p}}.
\label{eq:scale_ambiguity}
\end{equation}
Thus $\rho$ is scale-invariant. DGGT inherits per-scene normalization of VGGT~\citep{vggt}, making its unit clip-dependent and non-metric. FOV also requires calibration: decoder intrinsics can differ from the physical camera's $\mathbf{K}^{\mathrm{phys}}_i$. Per-clip calibration $\gamma=(\eta_s,\eta_x,\eta_y)$ uses $\eta_s=\log s$ and $\eta_q=N^{-1}\sum_i\log\tan(\phi_{q,i}/2)$ for $q\in\{x,y\}$; $s$ is metres per DGGT unit. During training, we compute median DGGT-to-LiDAR optical-axis depth ratios over valid pixels within frames, reject outlying frame estimates, and invert the median across retained frames to obtain $s$. FOV targets use DGGT predictions on target RGB. At inference, the model predicts $\gamma$ without target RGB or LiDAR. Given text $T$, requested camera $\mathbf{C}$, HD map $M$, and actor tracks $G$, DriveReGen models $\mathcal F$, a directional RGB sky atlas $\mathcal E$ shared across views and used as the background at infinity, and $\gamma$:
\begin{equation}
p\big(\mathcal{F},\ \mathcal{E},\ \gamma \;\big|\; T,\ \mathbf{C},\ M,\ G).
\label{eq:task}
\end{equation}

\subsection{Generating in the Reconstruction State}
\label{sec:reconstruction_generation}

\begin{figure}[!t]
    \centering
    \includegraphics[width=\linewidth]{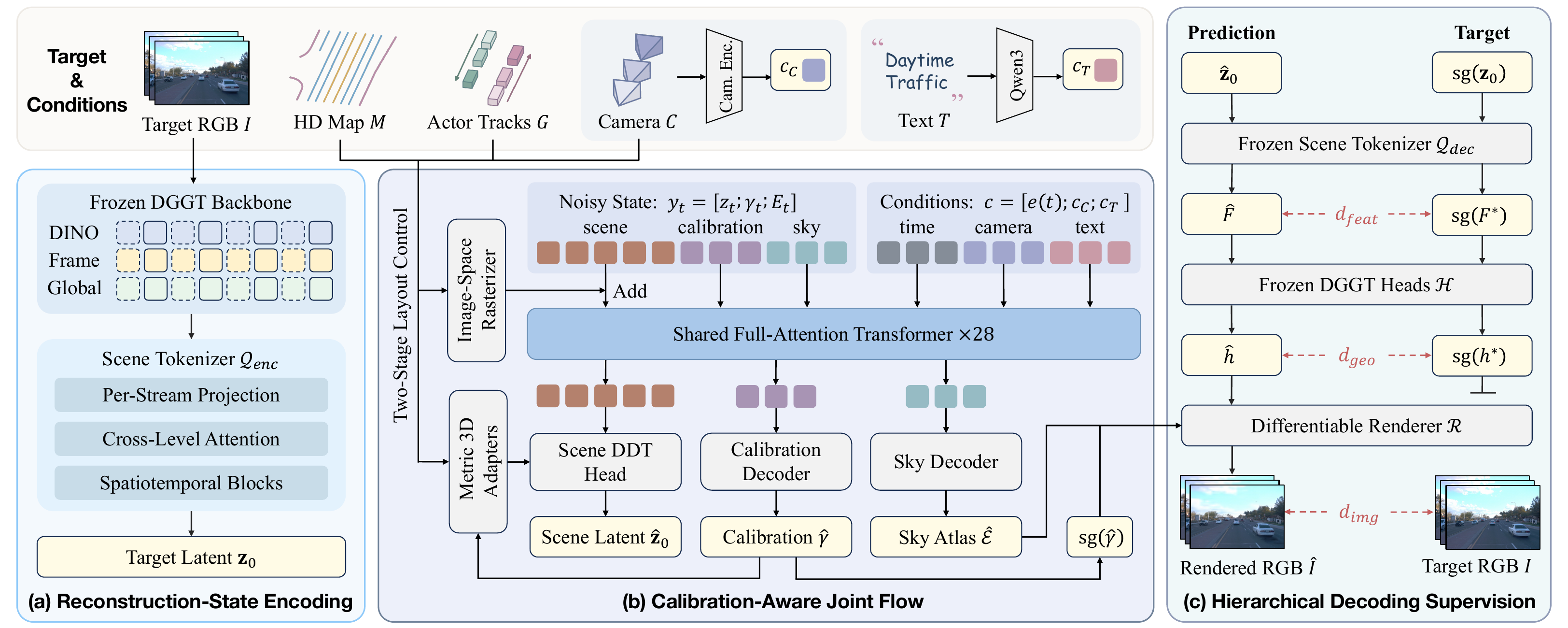}
    \caption{Training pipeline of DriveReGen. \textbf{(a)} The tokenizer compresses DGGT features of target RGB into scene latents while preserving decoded Gaussian size-to-depth ratios. \textbf{(b)} A joint flow denoises scene latents, calibration (metric scale and two decoder FOVs), and sky. Two-stage layout conditioning: image-space rasters align HD maps and actor tracks in requested views; calibration converts metric layouts into per-view ray and depth cues for map and actor adapters. \textbf{(c)} Hierarchical Decoding Supervision trains the flow with feature, geometry, and requested-view image losses backpropagated through frozen decoders and rendering. $\operatorname{sg}$ denotes stop-gradient. }
    \label{fig:driveregen_overview}
\end{figure}

We compress the multi-level reconstruction state with a tokenizer, constrain decoded Gaussian size-to-depth ratios, and couple all outputs via a full-attention transformer at a shared noise time.

\textbf{Scene tokenizer.} The frozen heads read the reconstruction state $\mathcal{F}$ from Sec.~\ref{sec:prelim}, but four levels with three $1{,}024$-dimensional streams each give $12{,}288$ variables per frame--patch---too large and redundant for a diffusion model to generate directly. We therefore encode each location as a $1{,}024$-dimensional latent with $\mathcal{Q}_{\mathrm{enc}}$. Since the levels describe the same location but the streams carry different signals, $\mathcal{Q}_{\mathrm{enc}}$ projects each stream separately at every level and then pools the levels with a learned attention query. The tokenizer decoder $\mathcal{Q}_{\mathrm{dec}}$ reconstructs four levels via this $12{:}1$ bottleneck.

\textbf{Preserving the size-to-depth ratio.} Feature reconstruction of $\mathcal{F}$ does not directly constrain decoded size relative to depth. Rendering also admits size--opacity ambiguity: a smaller splat with higher opacity can produce nearly the same image. The wrong ratio makes a splat too small or too large for its decoded depth. We therefore directly match the ratio at corresponding pixels:
\begin{equation}
\mathcal{L}_{\rho}
=\mathbb{E}_{(i,p)\in\Omega}
\left|
\log\rho_{i,p}\!\left(
\mathcal{Q}_{\mathrm{dec}}(\mathcal{Q}_{\mathrm{enc}}(\mathcal{F}))
\right)
-\log\rho_{i,p}(\mathcal{F})
\right|.
\label{eq:size_depth_consistency}
\end{equation}
Here $\rho_{i,p}(\mathcal{X})$ is decoded from state $\mathcal{X}$ by the frozen heads. The support $\Omega$ contains valid, static, non-sky pixels with sufficient opacity in the direct and round-trip decodes. The log difference assigns equal penalty to multiplicative ratio errors $k$ and $1/k$ and vanishes exactly when size and depth change by the same local factor. App.~\ref{app:representation} details the support and auxiliary objectives. We pretrain the tokenizer with this loss and feature reconstruction, then freeze it for joint flow training.

\textbf{Joint flow.} The tokenizer encodes $\mathcal{F}$ into frame--patch tokens $\mathbf{z}$, whereas the other outputs have scene-wide scope: $\mathcal{E}$ is a directional RGB atlas shared by all views, and $\gamma$ specifies one metric scale and two decoder FOVs for the clip. We concatenate these outputs as $\mathbf{y}=[\mathbf{z};\mathcal{E};\gamma]$ and train one conditional rectified flow to denoise them jointly~\citep{rectifiedflow}. The three groups, indexed by $r$, share $t$ but receive independent standard Gaussian noise. Following RAEv2's high-dimensional DiT design~\citep{raev2}, a shared full-attention transformer processes all noisy outputs and conditions, giving the calibration decoder access to the current scene state. A DDT head predicts the clean scene component, while separate decoders predict the clean sky and calibration components, forming $\widehat{\mathbf y}_0=[\widehat{\mathbf z}_0;\widehat{\mathcal E};\widehat\gamma]$. The calibration decoder precedes the DDT head and supplies $\widehat\gamma$ for metric layout conditioning in the same flow step. The floor $\delta_t=\max(t,t_0)$ caps the loss weight.

\begin{equation}
\mathbf y_t=(1-t)\mathbf y+t\boldsymbol\epsilon,\quad
\mathcal L_{\mathrm{RF}}=\sum_r\mathbb E\!\left[
w_r(t)\delta_t^{-2}\|\widehat{\mathbf y}^{\,r}_0-\mathbf y^r\|_2^2\right].
\label{eq:joint_flow}
\end{equation}
Apps.~\ref{app:representation} and~\ref{app:calibration} detail sky atlas construction and calibration targets. App.~\ref{app:objectives} specifies loss weights and $t_0$; App.~\ref{app:sampling} gives the Euler grid, whose model calls all satisfy $t\geq t_0$.

\textbf{Sliding-window generation.} To generate longer clips, training includes crops that retain the parent clip's coordinates and calibration targets. Since all windows describe one scene, they must share its scale and FOV. We therefore blend overlapping-window velocities at each denoising step, jointly updating shared calibration and sky states with the full-sequence latent, as detailed in App.~\ref{app:sliding_windows}.

\subsection{Calibration-Aware Layout Conditioning}
\label{sec:calibration_conditioning}

We use the generated decoder calibration $\widehat\gamma$ to express metric layouts $M,G$ as per-view reconstruction rays and depths. Its scale $\widehat{s}$ also converts requested camera translations to reconstruction units. Our two-stage layout control uses these cues to guide scene content and learned 3D placement.

\textbf{Layout encoding.} Let $\mathbf C=\{\mathbf K_i^{\mathrm{phys}},\mathbf T_i^{\mathrm{met}}\}_{i=1}^{N}$ specify physical intrinsics on the normalized canvas and metric camera-to-world poses. Generated calibration gives scale $\widehat s=e^{\widehat\eta_s}$ and decoder FOVs $\widehat\phi_q=2\arctan(e^{\widehat\eta_q})$, $q\in\{x,y\}$, defining clip-shared $\mathbf K^{\mathrm{rec}}=\mathbf K(\widehat\phi_x,\widehat\phi_y)$. Requested intrinsics determine the layout projection, while generated FOVs define the decoder rays. For a metric camera-frame layout point $\mathbf x_i$ with positive axial depth $x_{i,z}$, physical projection gives the homogeneous pixel $\bar{\mathbf p}_i=(u_i,v_i,1)^\top$. We then obtain its decoder ray $\mathbf r_i$ and conditioning coordinate $\mathbf q_i$ as
\begin{equation}
\bar{\mathbf p}_i=\mathbf K_i^{\mathrm{phys}}\mathbf x_i/x_{i,z},
\qquad
\mathbf r_i=(\mathbf K^{\mathrm{rec}})^{-1}\bar{\mathbf p}_i,
\qquad
\mathbf q_i=(x_{i,z}/\widehat s)\mathbf r_i.
\label{eq:metric_calibration}
\end{equation}
The layout adapters guide generation with these decoder rays and depths. We construct Gaussians from the frozen heads' predictions using decoder intrinsics and requested poses, bypassing the camera head. For rendering, we map each centre to the point obtained by backprojecting its source pixel at the same depth with physical intrinsics. We apply the corresponding transform to its covariance and retain temporal fusion (physical-$K$ export, App.~\ref{app:calibration}). We render the exported scene at the requested poses, dividing translations by $\widehat s$. At each timestamp, camera shifts change only the rendering pose, while the exported scene remains fixed.

\textbf{Two-stage layout control.} $M,G$ and the requested camera $\mathbf C$ share the same metric world frame, so $\mathbf C$ directly determines their requested-view 2D projections. After the shared transformer, the calibration decoder recovers $\widehat\gamma$, which we use to encode this metric geometry as reconstruction-space cues. We thus use two stages per flow step: image-space conditioning before calibration decoding, then calibration-guided metric conditioning.

The first stage aligns scene content with the projected layout. $\mathbf C$ defines the requested views, so projecting $M,G$ under $\mathbf C$ gives target locations for map elements and actors. We encode their dimensionless rasters as patch features and add them to the embeddings of $\mathbf z_t$ before the shared transformer. This yields view-aligned map and actor features on each frame's patch grid.

The second stage uses clean $\widehat\gamma$ to apply Eq.~\ref{eq:metric_calibration}, expressing metric map samples and actor box corners as reconstruction rays and depths at the same pixels. For maps, each patch retains the nearest valid sample per semantic group, represented by ray ratios and log depth with validity flags for missing groups. For actors, we combine the eight mapped box corners with normalized camera-frame velocity. We encode map and actor features with separate MLPs, then pool actor embeddings onto patches using projected coverage and depth weights that favor nearer actors where projections overlap. The resulting patch-aligned features modulate DDT blocks through adaptive normalization and residual gating, providing position and size cues at the corresponding layout pixels.

Together, the first stage aligns scene content with the projected layout, while the second uses clean $\widehat\gamma$ to supply per-view ray and depth cues for learned 3D placement through the DDT head.

\subsection{Hierarchical Decoding Supervision}
\label{sec:hds}

Sec.~\ref{sec:reconstruction_generation} trains a joint flow for the clean scene latent $\widehat{\mathbf z}_0$, sky atlas $\widehat{\mathcal E}$, and calibration $\widehat\gamma$ using $\mathcal L_{\mathrm{RF}}$ in Eq.~\ref{eq:joint_flow}. Because this loss precedes the tokenizer decoder, frozen reconstruction heads, and requested-view renderer, it does not directly constrain the decoded reconstruction state, dense-head predictions, or requested-view RGB. Hierarchical Decoding Supervision (HDS) adds feature, geometry, and requested-view image losses to improve rendering quality.

Our design principle is to use the frozen decoding path as a measurement function and compare predictions at increasingly task-specific interfaces. Let $\mathbf z_0=\mathcal Q_{\mathrm{enc}}(\mathcal F)$ be the clean training target. We decode $\widehat{\mathbf z}_0$ and $\mathbf z_0$ into $\widehat{\mathcal F}=\{\widehat{\mathbf J}_i^\ell\}_{i,\ell}$ and $\mathcal F^\star=\{\mathbf J_i^{\ell\star}\}_{i,\ell}$ with $\mathcal Q_{\mathrm{dec}}$ from Sec.~\ref{sec:reconstruction_generation}. Feature-level supervision compares $\widehat{\mathbf J}_i^\ell$ and $\mathbf J_i^{\ell\star}$ at the four levels $\ell\in\Lambda$, constraining the complete multi-level state from which the frozen heads decode their outputs. Since token-level agreement does not directly constrain decoded quantities, geometry-level supervision compares all dense-head outputs from $\widehat{\mathcal F}$ and $\mathcal F^\star$: depth, Gaussian attributes, dynamics, and the depth and Gaussian confidence maps.

These two levels do not yet test whether the scene, sky, and calibration jointly form the target image. HDS renders the native decoded scene using $\Phi_{\mathrm{dec}}(\mathbf C,\widehat\gamma)$, which rebases requested poses to the first-camera frame, divides translations by $\widehat s$, and uses generated decoder intrinsics. This training path precedes physical-camera export (App.~\ref{app:calibration}). We composite the native scene over $\widehat{\mathcal E}$ and compare it with target-window RGB $I$. Writing $\operatorname{sg}$ for stop-gradient, the objective is
\begin{equation}
\begin{array}{r@{\;}c@{\;}l@{\quad\quad}l}
\mathcal L_{\mathrm{HDS}}
&=&\rlap{$\displaystyle
\lambda_{\mathrm{feat}}d_{\mathrm{feat}}(
\widehat{\mathcal F},\mathcal F^\star)
+\lambda_{\mathrm{geo}}d_{\mathrm{geo}}(
\widehat{\mathbf h},\mathbf h^\star)
+\lambda_{\mathrm{img}}d_{\mathrm{img}}(\widehat I,I)$}&\\[6pt]
&=&\displaystyle\lambda_{\mathrm{feat}}d_{\mathrm{feat}}\!\left(
\mathcal Q_{\mathrm{dec}}(\widehat{\mathbf z}_0),
\operatorname{sg}\!\left[\mathcal Q_{\mathrm{dec}}(\mathbf z_0)\right]\right)
&\text{(feature-level loss)}\\[6pt]
&+&\displaystyle\lambda_{\mathrm{geo}}d_{\mathrm{geo}}\!\left(
\mathcal H(\widehat{\mathcal F}),
\operatorname{sg}\!\left[\mathcal H(\mathcal F^\star)\right]\right)
&\text{(geometry-level loss)}\\[6pt]
&+&\displaystyle\lambda_{\mathrm{img}}d_{\mathrm{img}}\!\left(
\mathcal R\!\left(\mathcal H(\widehat{\mathcal F}),\widehat{\mathcal E},
\Phi_{\mathrm{dec}}(\operatorname{sg}[\mathbf C],\operatorname{sg}[\widehat\gamma])\right),I\right).
&\text{(image-level loss)}
\end{array}
\label{eq:hds}
\end{equation}
Here $\mathcal H$ denotes the frozen heads and $\mathcal R$ the differentiable renderer. $d_{\rm feat}$ compares four reconstruction levels with normalized $\ell_1$ and cosine distances. $d_{\rm geo}$ uses detached teacher depth confidence to weight robust distances on depth, Gaussian attributes, and dynamics while comparing confidences without this weighting. $d_{\rm img}$ combines masked Charbonnier, weighted by the same confidence, with LPIPS on requested-view RGB, jointly evaluating scene and sky rendering under fixed $\Phi_{\mathrm{dec}}(\mathbf C,\widehat\gamma)$.

We stop target-branch gradients and freeze the tokenizer and heads. All three HDS terms supervise $\widehat{\mathbf z}_0$, and the image term also supervises $\widehat{\mathcal E}$. At each flow step, the same $\widehat\gamma$ conditions $\widehat{\mathbf z}_0$ through Stage~2 map and actor adapters, allowing all three terms to reach the calibration decoder. Stop-gradient in $\Phi_{\mathrm{dec}}$ blocks only the direct camera-construction path. The training objective is
\begin{equation}
\mathcal L_{\mathrm{train}}
=\mathcal L_{\mathrm{RF}}
+\mathcal L_{\mathrm{HDS}}
+\mathcal L_{\mathrm{aux}}.
\label{eq:flow_training}
\end{equation}
Here $\mathcal L_{\mathrm{aux}}$ collects direct calibration and sky support objectives, detailed in App.~\ref{app:objectives}. During training, target frames supply RGB and FOV supervision, while LiDAR anchors metric scale.

\section{Experiments}
\label{sec:experiments}

\subsection{Experimental Setup}
\label{sec:experimental_setup}

\textbf{Benchmark.} We evaluate scene generation, geometric control, camera offsets, and ablations on a shared benchmark of 404 front-view clips from the official Waymo validation split~\citep{waymo}. We sample two clips per scene at fixed, temporally separated positions, with details in App.~\ref{app:protocol}. DriveReGen predicts metric scale, whereas InfiniCube outputs metres. DGGT has no metric scale, so both DGGT-paired baselines are scaled by the requested-to-reconstructed trajectory ratio, which requires ego motion. The depth metrics in Tabs.~\ref{tab:generation} and~\ref{tab:da3_consistency} use the 288 clips with ego motion. Tab.~\ref{tab:lidar_road_depth} includes All clips and the common 288-clip subset, with static-ego clips only in All.

\textbf{Baselines.} WorldSplat, ScenDi, and CVD-STORM lack complete pretrained Gaussian pipelines for direct evaluation (App.~\ref{app:protocol}). We compare (1) InfiniCube~\citep{infinicube}, a voxel-guided video-to-Gaussian pipeline, and (2) two layout-controlled video models paired with frozen DGGT. The same frozen DGGT that decodes our states reconstructs Gaussians from their videos. OpenDWM CTSD-3.5~\citep{opendwm} is SD3.5-based and Waymo-trained; Cosmos3-Nano~\citep{cosmos3} supports map and actor control without Waymo-specific training. We include Cosmos3 to evaluate a practical alternative: Gaussian reconstruction from a strong pretrained video model. DriveReGen uses $(T,\mathbf C,M,G)$; baselines take $(T,M,G)$, using the same $\mathbf C$ for HD-map rendering.

\textbf{Metrics.} (1) For \emph{visual quality}, FID/FVD~\citep{fid,fvd} measure image/video quality and CLIP-T text alignment. $\Delta$FID measures changes after camera shifts. (2) For \emph{metric RGB--3D consistency}, we compare Gaussian depth with frozen DA2~\citep{depthanythingv2} pseudo-depth from the same rendered RGB, both in metres. AbsRel/$\delta_1$ measure their agreement over valid pairs; coverage is the fraction of valid non-sky pseudo-depth pixels with Gaussian depth. LiDAR-referenced AbsRel/RMSE/$\delta_1$ evaluate road and actor axial depth (Tab.~\ref{tab:lidar_road_depth}). Calibration MAE uses LiDAR-calibrated log-scale and DGGT-predicted decoder-FOV references from real videos (FOV in degrees). (3) For \emph{layout control}, frozen Waymo-pretrained monocular PGD~\citep{pgd} measures actor alignment via G-LET-mAP~\citep{let3dap} (mAP), recall (R), ATE (translation error, m) and AOE (orientation error, rad). Frozen PersFormer~\citep{persformer} reports lane F1/R (\%) and matched lateral X-error (m) against Waymo road-line/edge labels.

\subsection{Scene Generation and Geometric Control}
\label{sec:scene_generation_results}

\textbf{Generation quality.} In Tab.~\ref{tab:generation}, DriveReGen leads 3D generation methods in visual quality and RGB--3D consistency, with FID/FVD of $37.15/260.77$ versus $52.72/410.66$ for OpenDWM + DGGT and AbsRel $0.1581$. In Tab.~\ref{tab:video_quality}, it also outperforms OpenDWM and Cosmos3 videos in FID/FVD. Fig.~\ref{fig:experiment_overview} shows this pattern. InfiniCube misorients vehicles, OpenDWM + DGGT blurs details, and DriveReGen renders sharper vehicles with coherent geometry. Cosmos3's wide-angle views expose the hood and differ from Waymo's front camera despite strong videos, yielding higher FID/FVD. Despite longer training windows, our tokenizer improves FID/FVD over direct DGGT reconstruction with similar RGB--3D consistency (App.~\ref{app:tokenizer_fidelity}). App.~\ref{app:long_video} reports 29-frame metrics and two 57-frame examples beyond 10-frame training.

\setlength{\floatsep}{10pt}
\begin{table}[!t]
  \setlength{\abovecaptionskip}{4pt}
  \caption{Visual quality and metric RGB–3D consistency of complete pipelines, including scale estimation (App.~\ref{app:rgb_depth_protocol}). $^\dagger$References reconstruct observed images from DGGT features, directly or after tokenizer encoding and decoding. DriveReGen achieves the lowest FID, FVD, and AbsRel among generation methods, with strong text alignment measured by CLIP-T.}
  \label{tab:generation}
  \begin{center}
    \small
  \begin{tabular*}{\linewidth}{@{\extracolsep{\fill}}lcccccc@{}}
    \toprule
    \multicolumn{1}{c}{\multirow{2}{*}[-2pt]{Method}} & \multicolumn{3}{c}{Visual quality} & \multicolumn{3}{c}{Metric RGB--3D consistency (DA2)} \\
    \cmidrule(lr){2-4}\cmidrule(lr){5-7}
    & \multicolumn{1}{c}{FID$\downarrow$} & \multicolumn{1}{c}{FVD$\downarrow$} & \multicolumn{1}{c}{CLIP-T$\uparrow$}
    & \multicolumn{1}{c}{AbsRel$\downarrow$} & \multicolumn{1}{c}{$\delta_1\uparrow$} & \multicolumn{1}{c}{Cov. (\%)$\uparrow$} \\
    \midrule
    InfiniCube & 59.74 & 621.18 & 30.76 & \underline{0.2290} & \underline{0.6435} & 99.671 \\
    OpenDWM + DGGT & \underline{52.72} & \underline{410.66} & \textbf{31.21} & 0.3170 & 0.5827 & 99.898 \\
    Cosmos3 + DGGT & 64.83 & 782.83 & 30.82 & 0.4616 & 0.5452 & \underline{99.959} \\
    \textbf{DriveReGen (Ours)} & \textbf{37.15} & \textbf{260.77} & \underline{31.13} & \textbf{0.1581} & \textbf{0.7330} & \textbf{99.968} \\
    \midrule
    DGGT direct$^\dagger$ & 17.27 & 85.46 & 31.67 & 0.1496 & 0.7388 & 99.985 \\
    Tokenizer Round Trip$^\dagger$ & 13.47 & 78.83 & 31.63 & 0.1512 & 0.7342 & 99.974 \\
    \bottomrule
  \end{tabular*}
  \end{center}
\end{table}

\begin{table}[!t]
  \caption{Layout control under physical cameras at the original viewpoint. $^\dagger$Vehicle-only actor metrics, excluded from actor rankings. $^\ddagger$Detections on real images. DriveReGen improves lane F1 by $1.35$ percentage points and actor mAP by $0.0138$ ($12.4\%$ relative) over OpenDWM + DGGT, with lower errors for matched lanes and actors, indicating closer alignment with the requested layout.}
  \label{tab:placement}
  \begin{center}
    \small
  \begin{tabular*}{\linewidth}{@{\extracolsep{\fill}}lccccccc@{}}
    \toprule
    \multirow{2}{*}[-2pt]{Method} & \multicolumn{3}{c}{HD map (lane detection)} & \multicolumn{4}{c}{Track (actor detection)} \\
    \cmidrule(lr){2-4}\cmidrule(lr){5-8}
    & F1$\uparrow$ & R$\uparrow$ & X-Err$\downarrow$ & mAP$\uparrow$ & R$\uparrow$ & ATE$\downarrow$ & AOE$\downarrow$ \\
    \midrule
    InfiniCube$^\dagger$ & 8.66 & 5.05 & 0.808 & 0.0945 & 0.1822 & 0.8179 & 0.3472 \\
    OpenDWM + DGGT & \underline{11.08} & \underline{6.55} & \underline{0.746} & \underline{0.1113} & \underline{0.3283} & \underline{0.7892} & \underline{0.3616} \\
    Cosmos3 + DGGT & 10.17 & 6.18 & 0.788 & 0.0538 & 0.1426 & 0.8632 & 0.3775 \\
    \textbf{DriveReGen (Ours)} & \textbf{12.43} & \textbf{7.44} & \textbf{0.707} & \textbf{0.1251} & \textbf{0.3582} & \textbf{0.7682} & \textbf{0.3389} \\
    \midrule
    Real images$^\ddagger$ & 16.14 & 9.80 & 0.702 & 0.1957 & 0.4616 & 0.7310 & 0.1689 \\
    \bottomrule
  \end{tabular*}
  \end{center}
\end{table}

\begin{figure}[!t]
  \setlength{\abovecaptionskip}{4pt}
  \centering
  \includegraphics[width=\linewidth]{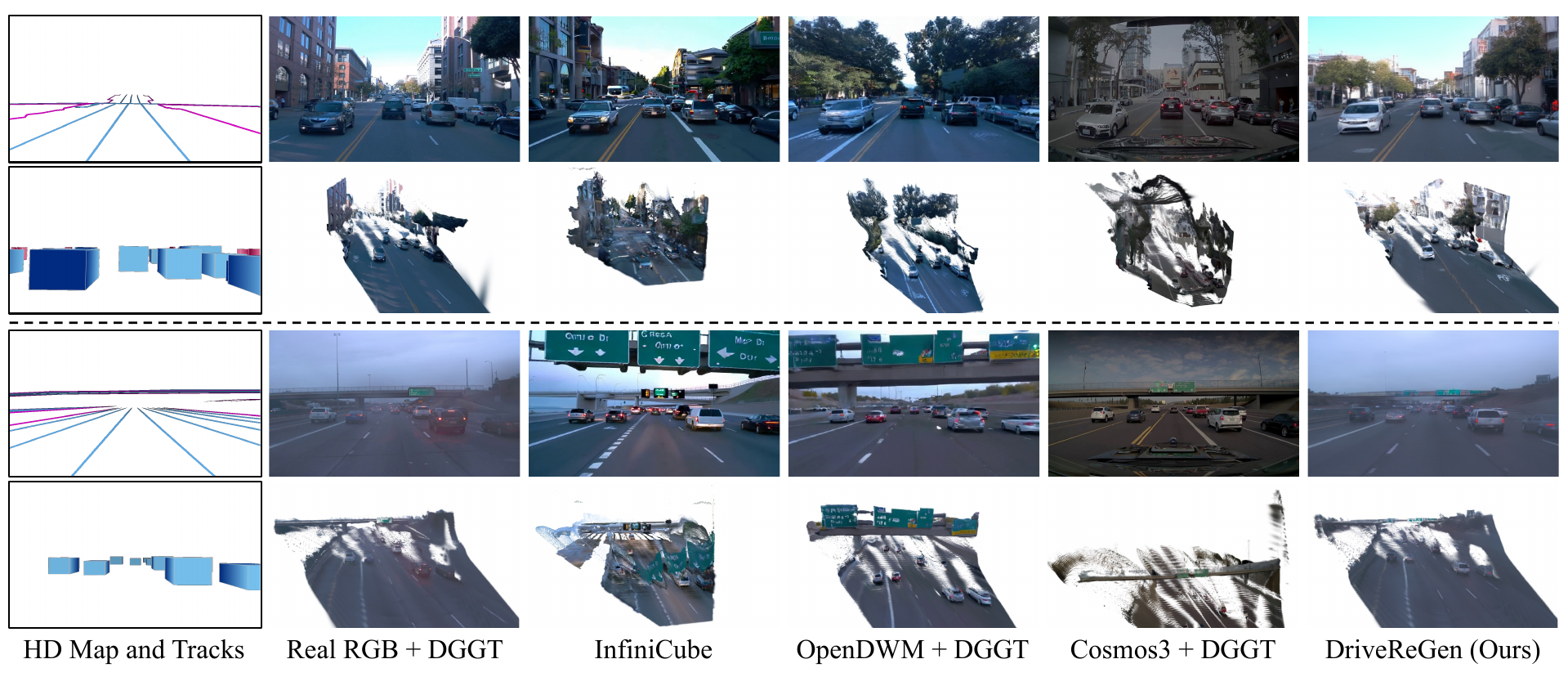}
  \caption{Qualitative comparison. RGB is shown above Gaussian renderings; static Gaussians are aggregated across all frames. Gaussians below real RGB are reconstructed by DGGT for visual reference only. InfiniCube has vehicle orientation errors; OpenDWM + DGGT blurs details; Cosmos3 shows a domain gap. DriveReGen yields more coherent geometry and more realistic rainy scenes.}
  \label{fig:experiment_overview}
\end{figure}

\begin{table}[!t]
  \setlength{\abovecaptionskip}{0pt}
  \setlength{\belowcaptionskip}{6pt}
  \caption{LiDAR-referenced road and actor depth. $^\dagger$References from observed video. The All setting uses the full benchmark; DGGT entries use ego-motion clips because their metric scale comes from ego trajectories. Generated scale lowers AbsRel from $0.1705$ to $0.0810$; physical-$K$ reaches $0.0802$, beating InfiniCube by $17.0\%/15.3\%$ in AbsRel/RMSE and $3.37$ points in $\delta_1$.}
  \label{tab:lidar_road_depth}
  \centering\small
  \setlength{\tabcolsep}{3pt}
  \begin{tabular*}{\linewidth}{@{\extracolsep{\fill}}llccc@{}}
    \toprule
    Clip set & Setting & AbsRel$\downarrow$ & RMSE (m)$\downarrow$ & $\delta_1\uparrow$ \\
    \midrule
    \multirow{4}{*}{All} & InfiniCube & 0.0966 & 2.1598 & 0.8935 \\
    & DriveReGen, $K^{\mathrm{rec}}$, $s_0$ & 0.1705 & 3.1743 & 0.6708 \\
    & DriveReGen, $K^{\mathrm{rec}}$ & 0.0810 & 1.8740 & 0.9243 \\
    & \textbf{DriveReGen, Physical $K$} & \textbf{0.0802} & \textbf{1.8289} & \textbf{0.9272} \\
    \midrule[\heavyrulewidth]
    \multirow{4}{*}{Ego-motion subset} & InfiniCube & 0.0975 & 2.1549 & 0.8967 \\
    & OpenDWM + DGGT & 0.2365 & 3.7931 & 0.6925 \\
    & Cosmos3 + DGGT & 0.4024 & 6.1207 & 0.6295 \\
    & \textbf{DriveReGen} & \textbf{0.0621} & \textbf{1.4376} & \textbf{0.9608} \\
    \midrule
    \multirow{2}{*}{Ego-motion subset} & DGGT direct$^\dagger$ & 0.0494 & 1.1258 & 0.9731 \\
    & Tokenizer round trip$^\dagger$ & 0.0548 & 1.2098 & 0.9587 \\
    \bottomrule
  \end{tabular*}
\end{table}

\textbf{Layout control.} In Tab.~\ref{tab:placement}, DriveReGen raises lane F1 from $11.08\%$ to $12.43\%$ over OpenDWM + DGGT and reduces lateral error. It also leads the actor rankings in mAP/recall and matched pose errors. InfiniCube reports vehicle-only scores; under this protocol, our mAP/recall is $0.3504/0.4846$ versus $0.0945/0.1822$ (Tab.~\ref{tab:vehicle_only_actor}). Higher detection scores and lower matched errors show closer alignment with the requested layouts than the video-to-Gaussian baselines. Fig.~\ref{fig:layout_control} shows qualitative examples; Tab.~\ref{tab:video_placement} additionally compares against original videos before DGGT reconstruction.

\begin{table}[t]
  \setlength{\abovecaptionskip}{0pt}
  \setlength{\belowcaptionskip}{5pt}
  \caption{Lateral offsets of fixed Gaussian scenes. DriveReGen renders its physical-$K$ export and leads all metrics at both offsets. Lane F1/recall and lateral X-error measure layout alignment; $\Delta$FID compares each method with its zero-offset baseline against original-view real images.}
  \label{tab:off_trajectory}
  \centering
    \small
    \setlength{\tabcolsep}{4pt}
  \begin{tabular*}{\linewidth}{@{\extracolsep{\fill}}lcccccccc@{}}
    \toprule
    \multirow{2}{*}[-2pt]{Method} & \multicolumn{4}{c}{Lateral camera offset: $2$\,m} & \multicolumn{4}{c}{Lateral camera offset: $4$\,m} \\
    \cmidrule(lr){2-5}\cmidrule(lr){6-9}
    & $\Delta$FID$\downarrow$ & F1$\uparrow$ & R$\uparrow$ & X-Err$\downarrow$ & $\Delta$FID$\downarrow$ & F1$\uparrow$ & R$\uparrow$ & X-Err$\downarrow$ \\
    \midrule
    InfiniCube & \underline{11.06} & \underline{5.75} & \underline{3.18} & \underline{0.860} & \underline{33.28} & \underline{2.67} & \underline{1.41} & \underline{0.976} \\
    OpenDWM + DGGT & 23.07 & 5.63 & 3.11 & 0.935 & 64.25 & 2.24 & 1.18 & 1.100 \\
    Cosmos3 + DGGT & 26.19 & 4.39 & 2.42 & 1.040 & 73.65 & 1.52 & 0.79 & 1.134 \\
    \textbf{DriveReGen (Ours)} & \textbf{9.27} & \textbf{11.52} & \textbf{6.64} & \textbf{0.748} & \textbf{26.04} & \textbf{7.31} & \textbf{4.01} & \textbf{0.822} \\
    \bottomrule
  \end{tabular*}
\end{table}

\textbf{LiDAR-referenced depth.} Tab.~\ref{tab:lidar_road_depth} compares rendered depth with LiDAR on 404 clips. Calibration uses all clips; DGGT-paired rows use ego-motion clips. Generated scale lowers AbsRel from $0.1705$ to $0.0810$; physical-$K$ reaches $0.0802$, with $17.0\%/15.3\%$ lower AbsRel/RMSE and a $3.37$-point $\delta_1$ gain over InfiniCube. On ego-motion clips, DriveReGen gives the best generator scores (AbsRel $0.0621$ versus $0.0975$--$0.4024$), with the lowest RMSE and highest $\delta_1$. Tokenizer round trip adds $0.0054$ AbsRel over DGGT direct; DriveReGen's AbsRel is only $0.013$ higher than DGGT direct.

\textbf{Camera offsets.} In Tab.~\ref{tab:off_trajectory}, DriveReGen leads all methods at both offsets in lane F1/recall and $\Delta$FID, with lower X-error. At $4$\,m, it reaches lane F1 $7.31\%$ and $\Delta$FID $26.04$ versus $2.67\%$ and $33.28$ for InfiniCube. We keep scenes and intrinsics fixed, scaling each offset by the method's scene scale. App.~\ref{app:larger_shifts} extends the test to $\pm6$\,m lateral and $+4$\,m forward shifts, where DriveReGen keeps the best lane alignment and FVD, and its $\pm6$\,m lane F1 exceeds every baseline's $4$\,m score.

\subsection{Sensitivity to Caption Details}
\label{sec:caption_details}

Tab.~\ref{tab:reduced_prompts} tests whether caption details omitted by the layouts affect the ranking. We generate one clip from each of 101 validation scenes with a full caption and a reduced prompt containing only scene type, weather, time of day, and lighting. The full captions are reference-derived and can include appearance details such as vehicle colours (App.~\ref{app:protocol}). DriveReGen retains the best FID/FVD, lane F1, and vehicle mAP under both prompts. The reduced prompt raises its FID from $66.26$ to $72.58$, while its lead in lane F1 and vehicle mAP remains unchanged.

\begin{table}[!t]
  \vspace{2pt}
  \setlength{\abovecaptionskip}{0pt}
  \setlength{\belowcaptionskip}{5pt}
  \caption{Full captions versus reduced prompts on 101 clips. Reduced prompts keep only scene type, weather, time of day, and lighting. Vehicle mAP follows Tab.~\ref{tab:vehicle_only_actor}. DriveReGen keeps the best FID, FVD, lane F1, and vehicle mAP without reference-derived caption details.}
  \label{tab:reduced_prompts}
  \centering
    \small
    \setlength{\tabcolsep}{3pt}
  \begin{tabular*}{\linewidth}{@{\extracolsep{\fill}}lcccccccccc@{}}
    \toprule
    \multirow{2}{*}[-2pt]{Method} & \multicolumn{5}{c}{Full caption} & \multicolumn{5}{c}{Reduced prompt} \\
    \cmidrule(lr){2-6}\cmidrule(lr){7-11}
    & FID$\downarrow$ & FVD$\downarrow$ & CLIP-T$\uparrow$ & F1$\uparrow$ & mAP$\uparrow$ & FID$\downarrow$ & FVD$\downarrow$ & CLIP-T$\uparrow$ & F1$\uparrow$ & mAP$\uparrow$ \\
    \midrule
    InfiniCube & 99.77 & 970.66 & 30.45 & 7.83 & 0.140 & \underline{101.01} & 877.79 & 29.92 & 10.16 & 0.100 \\
    OpenDWM + DGGT & \underline{95.07} & \underline{814.36} & \textbf{31.10} & \underline{10.71} & \underline{0.292} & 106.75 & \underline{867.33} & \underline{30.24} & \underline{10.68} & \underline{0.315} \\
    Cosmos3 + DGGT & 111.42 & 1184.89 & 30.39 & 9.39 & 0.148 & 105.51 & 1259.23 & 29.80 & 10.38 & 0.156 \\
    \textbf{DriveReGen (Ours)} & \textbf{66.26} & \textbf{583.38} & \underline{30.69} & \textbf{13.44} & \textbf{0.317} & \textbf{72.58} & \textbf{651.64} & \textbf{30.36} & \textbf{12.54} & \textbf{0.331} \\
    \bottomrule
  \end{tabular*}
\end{table}

\subsection{Ablation Studies}
\label{sec:ablation_studies}

\begin{table}[t]
  \setlength{\abovecaptionskip}{0pt}
  \setlength{\belowcaptionskip}{5pt}
  \caption{Calibration ablations after sampling with fixed latents. Ours uses generated scale and FOVs with full physical-$K$ export. Physical $K$ for decoding replaces generated decoder FOVs with requested intrinsics. MAE compares with LiDAR scale and DGGT FOVs; \textup{u}: unchanged. Generated scale and decoder FOVs lower AbsRel by $25.5\%$ and $9.5\%$, supporting scene-specific calibration.}
  \label{tab:calibration}
  \centering
    \small
  \begin{tabular*}{\linewidth}{@{\extracolsep{\fill}}lcccccc@{}}
    \toprule
    \multirow{2}{*}[-2pt]{Setting} & \multicolumn{3}{c}{Reference MAE} & \multicolumn{3}{c}{RGB--depth consistency} \\
    \cmidrule(lr){2-4}\cmidrule(lr){5-7}
    & log-$s$ MAE$\downarrow$ & FOV$_x$ ($^\circ$)$\downarrow$ & FOV$_y$ ($^\circ$)$\downarrow$ & AbsRel$\downarrow$ & $\delta_1\uparrow$ & Cov. (\%)$\uparrow$ \\
    \midrule
    \textbf{Ours} & \textbf{0.0541} & \textbf{1.589} & \textbf{1.121} & \textbf{0.1581} & \textbf{0.7330} & \textbf{99.968} \\
    Ours w/ fixed scale & 0.1600 & 1.589\textsuperscript{u} & 1.121\textsuperscript{u} & 0.2123 & 0.5880 & 99.968\textsuperscript{u} \\
    Physical $K$ for decoding & 0.0541\textsuperscript{u} & 8.287 & 5.332 & 0.1747 & 0.6912 & 99.959 \\
    \bottomrule
  \end{tabular*}
\end{table}

Tab.~\ref{tab:calibration} varies post-sampling calibration with fixed scene latents. \emph{Ours} uses the default physical-$K$ export, while \emph{Physical $K$ for decoding} replaces generated decoder FOVs with requested intrinsics. Tab.~\ref{tab:ablations} retrains conditioning and supervision variants. App.~\ref{app:training_ablation_protocol} specifies their settings and objectives.

In Tab.~\ref{tab:calibration}, predicted scale changes only depth conversion, reducing AbsRel by $25.5\%$ and improving $\delta_1$ by 14.50 percentage points over a training-set constant. In Tab.~\ref{tab:calibration_placement_full}, generated decoder FOVs improve layout control over training-set constants after sampling. These results support scene-specific calibration for metric RGB--3D consistency and requested-view layout alignment.

\emph{Fixed units} uses training-set scale and decoder-FOV constants during training and inference. \emph{Fixed S2 $\gamma$} uses these constants only in Stage 2 encoding, retaining 3D inputs, adapters, and generated calibration for decoding. Fixed units worsens RGB--depth consistency and layout alignment, supporting scene-specific calibration. Fixing only Stage 2 weakens layout control, reducing actor mAP from $0.1251$ to $0.0873$. Full and Fixed S2 $\gamma$ both retain joint generation, so their comparison isolates the contribution of calibration-aware conditioning.

\emph{w/o HDS} retains flow and auxiliary objectives. We cumulatively add requested-view image losses (\emph{RGB}), decoded geometry losses (\emph{Geometry}), and reconstruction-feature losses (\emph{Feature}), giving Full. RGB supervision improves FVD, depth consistency, and actor alignment. Geometry losses improve all four metrics, supporting direct constraints on 3D outputs. Feature matching lowers FVD only from $263.12$ to $260.77$. Its AbsRel and F1 gains are no smaller than those of the other two terms, consistent with every head reading the matched features. Full lowers FVD by $27.56$ over \emph{w/o HDS}. HDS adds about $16\%$ training time at the same update count but no inference overhead. Feature matching reuses features decoded for geometry losses, adding little cost.

\begin{table}[!t]
  \vspace{2pt}
  \setlength{\abovecaptionskip}{0pt}
  \setlength{\belowcaptionskip}{5pt}
  \caption{Training ablations of calibration and decoded supervision. Check marks show the HDS losses used in training. Against Full, Fixed units raises AbsRel by $52.6\%$, Fixed S2 $\gamma$ lowers actor mAP by $30.2\%$, and w/o HDS raises FVD by $10.6\%$, showing that each component contributes.}
  \label{tab:ablations}
  \centering\small
  \begin{tabular*}{\linewidth}{@{\extracolsep{\fill}}lccccccc@{}}
    \toprule
    \multirow{2}{*}[-2pt]{Variant} & \multicolumn{3}{c}{HDS losses} & \multirow{2}{*}[-2pt]{FVD$\downarrow$} & \multirow{2}{*}[-2pt]{AbsRel$\downarrow$} & \multirow{2}{*}[-2pt]{F1$\uparrow$} & \multirow{2}{*}[-2pt]{mAP$\uparrow$} \\
    \cmidrule(lr){2-4}
    & RGB & Geometry & Feature & & & & \\
    \midrule
    Fixed units & \checkmark & \checkmark & \checkmark & 283.97 & 0.2413 & 11.51 & 0.0862 \\
    Fixed S2 $\gamma$ & \checkmark & \checkmark & \checkmark & 264.32 & 0.1668 & 11.40 & 0.0873 \\
    \midrule
    w/o HDS & -- & -- & -- & 288.33 & 0.1672 & 11.81 & 0.0919 \\
    + RGB & \checkmark & -- & -- & 274.85 & 0.1640 & 11.77 & 0.1150 \\
    + Geometry & \checkmark & \checkmark & -- & 263.12 & 0.1616 & 12.08 & 0.1179 \\
    \textbf{+ Feature (Full)} & \checkmark & \checkmark & \checkmark & 260.77 & 0.1581 & 12.43 & 0.1251 \\
    \bottomrule
  \end{tabular*}
\end{table}

\section{Conclusion}
\label{sec:conclusion}

DriveReGen generates 3D Gaussian driving scenes from metric layouts in reconstruction space. Generated scale and decoder FOVs provide per-view ray and depth cues for two-stage layout control, while HDS supervises decoded geometry and rendering. On Waymo, results show better visual quality, physical-camera layout control and shifted-view map alignment, with lower road/actor LiDAR depth errors than InfiniCube. We discuss limitations and failure cases in App.~\ref{app:limitations}.

\FloatBarrier
\subsection*{Acknowledgments}
This work was supported by the National Natural Science Foundation of China (No. U26A20168) and the China Postdoctoral Science Foundation (No. 2026T190409). This work also made use of the HPC Platform of Huazhong University of Science and Technology.
\subsection*{AI use statement}
In this work, we used generative AI tools to assist with experimental design and manuscript translation, and MiniMax-M3 to generate scene captions. We did not use generative AI to develop the core research ideas. Additionally, AI tools assisted with data-processing and evaluation code, parameter selection, and manuscript organization, drafting, and language editing. The authors inspected and tested the AI-assisted code, manually spot-checked the generated captions, and reviewed the manuscript. We take responsibility for the final content of this work, including AI-assisted manuscript text, scientific claims, implementation code, and other research artifacts.
\subsection*{Ethics statement}
DriveReGen generates controllable 3D driving scenes to support simulation and data augmentation research. Generated scenes could also be misrepresented as real traffic recordings. Moreover, generated scenes may inherit dataset biases or contain geometric errors. We therefore recommend clearly labeling synthetic outputs and checking their physical realism and scenario coverage before safety-critical use; they should complement, not replace, real-world safety validation. Data should be used and shared in accordance with the applicable terms of use and requirements for protecting personal privacy in source recordings and generated outputs.
\subsection*{Reproducibility statement}
We train on the Waymo training split using 32 NVIDIA A800 GPUs, BF16 data-parallel training, and a global batch size of 64. Front-view images are resized to a height of $350$ pixels and a width of $518$ pixels. Training clips contain 10--14 frames for tokenizer pretraining and 10 frames for flow training. The tokenizer is pretrained for 100,000 iterations using AdamW with a learning rate of $6\times10^{-4}$ and weight decay of $0.05$. Its schedule combines a 4,000-step linear warm-up with cosine decay. We freeze the pretrained tokenizer during joint flow training. We train the joint flow for 100,000 iterations with GMuon for two-dimensional parameters and AdamW for the rest, using weight decay $0.01$. GMuon uses momentum $0.95$, Nesterov updates, and five Polar Express Newton--Schulz iterations. The learning rate stays at $10^{-4}$ for 4,000 steps, then decays linearly to $10^{-5}$. Both stages use \texttt{LambdaLR} and AdamW $\epsilon=10^{-8}$. HDS ramps linearly from zero at step 5,000 to full weight at step 10,000. We evaluate EMA weights with decay $0.9999$. Sampling uses 50 Euler steps, layout CFG scale $1$, and text CFG scale $4$ for scene, calibration, and sky. The 57-frame examples use 10-frame windows $[0,10)$, $[7,17)$, $[14,24)$, $[19,29)$, $[26,36)$, $[33,43)$, $[40,50)$, and $[47,57)$, with zero-based indexing. All CFG branches retain the requested cameras. App.~\ref{app:methods} details architecture, loss weights, and window blending.
\bibliography{iclr2027_conference}
\bibliographystyle{iclr2027_conference}
\clearpage
\appendix
\setcounter{topnumber}{4}
\setcounter{totalnumber}{4}
\renewcommand{\floatpagefraction}{0.85}
\setlength{\textfloatsep}{12pt plus 2pt minus 2pt}
\setlength{\floatsep}{10pt plus 2pt minus 2pt}
\makeatletter
\setlength{\@fptop}{0pt}
\setlength{\@fpsep}{14pt plus 2pt minus 2pt}
\makeatother
\section{Additional Method Details}
\label{app:methods}
We supplement the main method with target construction, conditioning, losses, and sampling.

\subsection{Reconstruction Targets and Scene Tokenizer}
\label{app:representation}

\textbf{State and tokenizer.} The tokenizer in Sec.~\ref{sec:reconstruction_generation} operates on patch tokens, excluding camera and register tokens. A local convolutional branch mixes neighboring patches, while attention within frames and across time at each patch adds broader context. The decoder uses the same attention axes and learned queries to recover the four reconstruction levels through separate output heads.

\textbf{Tokenizer supervision.} We combine normalized MSE and cosine feature losses, weighted by $1$ and $0.2$, with Huber matching of DGGT's dense-head outputs at weight $0.6$. Dynamic-mask BCE and a lifespan penalty use weights $0.2$ and $0.01$ to supervise the static--dynamic split and static persistence. The size--depth loss in Eq.~\ref{eq:size_depth_consistency} has weight $0.3$ and uses valid static, non-sky pixels with opacity above $0.05$ in both direct and reconstructed predictions. Each rendering loss, against DGGT outputs or observed RGB, has weight $0.3$ and combines MSE with $0.1$ LPIPS. To make decoding robust to errors in generated latents, we also reconstruct DGGT features from $\mathbf z+\xi\boldsymbol\epsilon$, with $\boldsymbol\epsilon\sim\mathcal N(\mathbf0,\mathbf I)$ and $\xi\sim\mathcal U(0,0.8)$. Matching $\rho$ constrains size relative to depth independently of their common scale.

\textbf{Frozen generation interface.} We standardize flow latents as $\widetilde{\mathbf z}=(\mathbf z-\boldsymbol\mu_z)/\boldsymbol\sigma_z$ using fixed training-set channel statistics. We undo this transform before decoding, retaining gradients for HDS.

\textbf{Sky target.} The sky atlas $\mathcal E$ covers the upper hemisphere in the teacher's first-camera frame. Each direction takes RGB from the visible frame with highest sky confidence. We fill missing regions from neighboring observations and retain an observation mask for loss weighting. The $128\times256$ atlas is packed into $8\times8$ RGB patches and standardized directly, bypassing the scene tokenizer.

\subsection{Calibration Targets and Coordinate Interfaces}
\label{app:calibration}

\textbf{Calibration targets.} We estimate scale from paired DGGT and LiDAR optical-axis depths. For valid pixels $V_i$ and frames $\mathcal I$ retained after rejecting outlying frame estimates,
\begin{equation}
r_i=\operatorname{median}_{p\in V_i}
\frac{d^{\mathrm{teacher}}_{i,p}}{d^{\mathrm{LiDAR}}_{i,p}},
\qquad
s=\left(\operatorname{median}_{i\in\mathcal I}r_i\right)^{-1},
\qquad \eta_s=\log s.
\label{eq:app_scale_target}
\end{equation}
We use finite, positive teacher depths and LiDAR depths between $1$ and $80$\,m, requiring at least 64 valid pairs per frame. Frame ratios farther than $3.5\times1.4826\,\mathrm{MAD}$ from their median are rejected, where MAD is the median absolute deviation. Scale and FOV validity are checked separately, and invalid channels are excluded from supervision.

\textbf{Reconstruction cameras.} Let $\mathbf T_a$ be the reference camera's metric camera-to-world pose. We rebase requested poses to this frame and divide translations by $\widehat s$ to match reconstruction units:
\begin{equation}
\begin{gathered}
\mathbf T_a^{-1}\mathbf T_i^{\mathrm{met}}
=\begin{bmatrix}\mathbf R_i^a&\mathbf t_i^a\\\mathbf 0^{\top}&1\end{bmatrix},
\qquad
\mathbf T_i^{\mathrm{rec}}
=\begin{bmatrix}\mathbf R_i^a&\mathbf t_i^a/\widehat s\\\mathbf 0^{\top}&1\end{bmatrix},\\
\Phi_{\mathrm{dec}}=\left\{(\mathbf T_i^{\mathrm{rec}})^{-1},\mathbf K^{\mathrm{rec}}\right\}_i,
\qquad
\Phi_{\mathrm{phys}}=\left\{(\mathbf T_i^{\mathrm{rec}})^{-1},\mathbf K_i^{\mathrm{phys}}\right\}_i.
\end{gathered}
\label{eq:app_reconstruction_camera}
\end{equation}
Native Gaussian construction and HDS use $\Phi_{\mathrm{dec}}$, bypassing the camera head. Let $\mathbf c_i=\mathbf t_i^a/\widehat s$, $\mathbf A_i=(\mathbf K_i^{\mathrm{phys}})^{-1}\mathbf K^{\mathrm{rec}}$, and $\mathbf J_i=\mathbf R_i^a\mathbf A_i(\mathbf R_i^a)^\top$. For predicted depth $d_{i,p}$ in reconstruction units, the centre construction in Eq.~\ref{eq:state} and its source-camera conversion for physical export give
\begin{equation}
\begin{aligned}
\boldsymbol\mu_{i,p}
&=\mathbf R_i^a(\mathbf K^{\mathrm{rec}})^{-1}\bar{\mathbf p}\,d_{i,p}+\mathbf c_i,\\
\boldsymbol\mu'_{i,p}
&=\mathbf J_i(\boldsymbol\mu_{i,p}-\mathbf c_i)+\mathbf c_i
=\mathbf R_i^a(\mathbf K_i^{\mathrm{phys}})^{-1}\bar{\mathbf p}\,d_{i,p}+\mathbf c_i.
\end{aligned}
\label{eq:app_physical_export}
\end{equation}
Thus centre conversion is equivalent to physical-camera backprojection of the same predicted depth. Covariances transform as $\boldsymbol\Sigma'_{i,p}=\mathbf J_i\boldsymbol\Sigma_{i,p}\mathbf J_i^\top$. Colour, opacity and dynamic attributes remain unchanged. We retain generated scale and temporal fusion, fix each Gaussian's source camera, and render the exported scene under $\Phi_{\mathrm{phys}}$ without LiDAR fitting, reusing it across camera offsets.

\textbf{Layout encoding.}
\label{app:layout_encoding}
Both intrinsic matrices use the same normalized image canvas and have last row $(0,0,1)$. For a metric camera-frame layout point $\mathbf x_i$ with positive depth, $\bar{\mathbf p}_i=(u_i,v_i,1)^\top=\mathbf K_i^{\mathrm{phys}}\mathbf x_i/x_{i,z}$. With $\widehat s>0$ and nonsingular intrinsics, Eq.~\ref{eq:metric_calibration} gives
\begin{equation}
\mathbf K^{\mathrm{rec}}\mathbf q_i=\mathbf K_i^{\mathrm{phys}}\mathbf x_i/\widehat s,
\qquad q_{i,z}=x_{i,z}/\widehat s>0,
\qquad \mathbf A_i\mathbf q_i=\mathbf x_i/\widehat s.
\label{eq:app_layout_identity}
\end{equation}
Perspective division removes $\widehat s$, so $\pi(\mathbf K^{\mathrm{rec}}\mathbf q_i)=\pi(\mathbf K_i^{\mathrm{phys}}\mathbf x_i)$: the condition preserves the physical-camera pixel and converts its axial depth to reconstruction units. Decoder intrinsics have zero skew, principal point $(1/2,1/2)$, and focal lengths $f_q=[2\tan(\widehat\phi_q/2)]^{-1}$ for $q\in\{x,y\}$. Physical intrinsics retain the supplied principal point on the same canvas. The identity $\mathbf A_i\mathbf q_i=\mathbf x_i/\widehat s$ reverses the condition's intrinsic remapping in its source camera. These coordinates provide per-view adapter conditions. Gaussian centres are constructed separately from predicted depths as in Eq.~\ref{eq:app_physical_export}.

\subsection{Joint Generator and Structured Conditioning}
\label{app:conditioning}

Shared attention gives calibration decoding access to the scene state, and the decoded calibration supplies ray and depth cues to the scene head within the same flow step.

\begin{table}[!t]
\setlength{\belowcaptionskip}{5pt}
\caption{Shared-attention mRoPE positions on an $H_p\times W_p$ patch grid. Here $r_i=24f_i/\mathrm{fps}$ for frame index $f_i$, and $(y,x)$ are patch indices. Sky coordinates use unit directions $\mathbf d_j$ and $\mathbf 1=(1,1,1)$.}
\label{tab:app_shared_mrope}
\centering
  \small
\begin{tabular}{ll}
\toprule
Token / feature & mRoPE coordinates \\
\midrule
Scene patch; map / actor features & $(r_i,y,x)$ \\
Camera & $(r_i,\lfloor H_p/2\rfloor,\lfloor W_p/2\rfloor)$ (grid centre) \\
Sky atlas patch $j$ & $15000\,\mathbf 1+8\mathbf d_j$ \\
Calibration & $(15100,15100,15100)$ \\
Text / noise-time & $(0,0,0)$ (no rotary phase) \\
\bottomrule
\end{tabular}

\end{table}

\textbf{Stage 1: Image-space conditioning.} The shared transformer has two configurations: 28 blocks with 20 attention heads, head dimension 72, and hidden size 1,440, or 24 blocks with 16 attention heads, head dimension 72, and hidden size 1,152. We encode map and actor rasters with separate convolutional stems, adding their features to scene patches. Three-axis mRoPE aligns scene and condition tokens (Tab.~\ref{tab:app_shared_mrope}).

\textbf{Stage 2: Metric conditioning.} After shared attention, a lightweight decoder predicts clean $\widehat\gamma$. For the physical-camera pixel $(u_i,v_i)$ and axial depth $x_{i,z}$ in Eq.~\ref{eq:metric_calibration}, the map and actor features are
\begin{equation}
\psi_i=
\begin{bmatrix}
q_{i,x}/q_{i,z}\\
q_{i,y}/q_{i,z}\\
\log q_{i,z}
\end{bmatrix}
=
\begin{bmatrix}
2\tan(\widehat\phi_x/2)(u_i-\tfrac12)\\
2\tan(\widehat\phi_y/2)(v_i-\tfrac12)\\
\log x_{i,z}-\log\widehat s
\end{bmatrix}.
\label{eq:app_layout_features}
\end{equation}
Since $\tan(\widehat\phi_q/2)=e^{\widehat\eta_q}$ and $\log\widehat s=\widehat\eta_s$, the first two entries depend on decoder FOVs, while scale converts depth. The map and actor adapters encode these features.

\textbf{DDT head.} The DDT head has two blocks with 2048 channels, 16 attention heads, and SwiGLU feed-forward layers with 5461 intermediate channels. Each block uses RMSNorm with condition-dependent shifts, scales, and residual gates. The modulation and final output projections are zero-initialized. The two blocks contain 151.1M parameters.

\subsection{Training Objectives}
\label{app:objectives}
\label{app:hds}

We give the loss weights and comparison spaces that supplement Eqs.~\ref{eq:joint_flow}--\ref{eq:flow_training}.

\textbf{Joint flow.} With $t_0=0.05$, Eq.~\ref{eq:joint_flow} weights squared clean-prediction errors by $\delta_t^{-2}$ in standardized coordinates. The implementation computes the same loss by comparing $(\mathbf y_t-\widehat{\mathbf y}_0)/\delta_t$ with $(\mathbf y_t-\mathbf y)/\delta_t$. Training can sample $t<t_0$, where this weighting factor is capped at $400$ and the clean target remains $\mathbf y$. We aggregate these errors across the three output groups as
\begin{equation}
\mathcal L_{\mathrm{RF}}=D_z+0.5D_{\mathcal E}+0.1D_\gamma.
\label{eq:app_rf_reductions}
\end{equation}
Here $D_z$ averages over scene tokens and $D_\gamma$ over valid calibration channels. $D_{\mathcal E}$ separately averages observed and completed sky regions with weights $1$ and $0.05$, giving completed values weaker supervision independently of region size. Samples without observed sky contribute zero to $D_{\mathcal E}$.

\textbf{Decoded supervision.} For $d_{\rm feat}$, mean absolute error uses LayerNorm across token channels, while cosine distance uses the original tokens. We sum these distances to compare normalized values and token directions, averaging over the four reconstruction levels. For $d_{\rm geo}$, Smooth-$\ell_1$ compares log depth, Gaussian RGB, opacity and log scales, sigmoid dynamic probabilities, and confidences in $\log(1+c)$ space. Rotation uses $1-|\widehat q^\top q^\star|$ for unit quaternions, treating opposite signs equally. The four Gaussian attribute groups are averaged, with confidence weighting as defined in Sec.~\ref{sec:hds}.

\textbf{Requested-view images and gradients.} Image supervision covers the full canvas, combining confidence-weighted Charbonnier with spatial LPIPS at coefficient $0.01$. Feature and geometry losses use weight $(1-t)^2$, multiplied by a cubic smoothstep gate that decreases from one at $t=0.3$ to zero at $t=0.7$. Following Free-Range Gaussians~\citep{freerangegaussians}, the Charbonnier weight is $\min(1,(1-t)/0.9)^5$. LPIPS uses the same weight but is disabled for $t\geq0.7$. All outer HDS coefficients are $1$. We fix $\Phi_{\mathrm{dec}}$ and stop image-loss gradients through the predicted sky mask. Stage~2 gradients to calibration use a multiplier of zero for 5k training steps, rising linearly to one at 15k.

\textbf{Auxiliary supervision.} Direct calibration uses valid-channel Smooth-$\ell_1$ with weight $1$ in the unstandardized log coordinates of App.~\ref{app:calibration}. BCE and Dice supervise patch-level and refined sky masks with weights $0.05$ and $0.1$, respectively. Photometric and perceptual sky-view losses compare the reprojected atlas with observed sky RGB, with overall weight $1$. This path bypasses Gaussian rendering but retains predicted-FOV gradients, complementing the fixed-camera HDS image loss.

\subsection{Training and Sampling}
\label{app:sampling}

\textbf{Conditional sampling.} Starting from $\mathbf y^{(0)}\sim\mathcal N(\mathbf 0,\mathbf I)$, we take $N=50$ Euler steps with time shift $a=10$. Set $u_k=1-k/N$ and $t_k=a u_k/[1+(a-1)u_k]$ for $k=0,\ldots,N$. At each $k<N$, we obtain the guided clean prediction $\widehat{\mathbf y}_{0,k}$ and update \[ \widehat{\mathbf v}_k=(\mathbf y^{(k)}-\widehat{\mathbf y}_{0,k})/t_k,\qquad \mathbf y^{(k+1)}=\mathbf y^{(k)}+(t_{k+1}-t_k)\widehat{\mathbf v}_k. \] The smallest model-call time is $t_{N-1}=10/59\approx0.1695>t_0$, so $\delta_{t_k}=t_k$ at every call and the denominator floor is inactive during sampling. The endpoint $t_N=0$ requires no model evaluation, and the final Euler step returns the guided clean prediction.

For classifier-free guidance (CFG), we use $\mathrm{TC}=(T,\mathbf C)$ and $\mathrm{TCMG}=(T,\mathbf C,M,G)$. Text CFG removes only $T$ from the $\mathrm{TCMG}$ branch, while layout CFG compares $\mathrm{TCMG}$ with $\mathrm{TC}$. All branches retain $\mathbf C$. Layout guidance affects only the scene latent; sky, calibration, and sky masks use text guidance with layout conditions retained.

\textbf{Sliding-window training and inference.}
\label{app:sliding_windows}
Training allocates 75\% of updates to independent windows and 25\% to crops in the parent reconstruction's coordinates, retaining its frame indices and calibration targets. Inference maintains one full-sequence latent and shared calibration and sky states. At each denoising step, we blend overlapping-window velocities and update all states together.

\textbf{Decoding and rendering.} The sky atlas supplies background colour through the remaining transmittance. New camera views reuse the decoded Gaussian scene and sky atlas without resampling.

\section{Additional Experimental Details}
\label{app:experiments}

We supplement the main experiments with evaluation details and inference costs, a direct comparison with video generators, tokenizer fidelity, and additional qualitative results.

\subsection{Evaluation Details}
\label{app:protocol}

\textbf{Clips and baselines.} For each Waymo validation scene, we take the first 10 front-view frames from each of two fixed, temporally separated segments at 10\,Hz. For fairness, failed outputs from all methods remain in evaluation. Each generative method generates one sample per clip. App.~\ref{app:statistics} reports seed variability and scene-level paired tests. Outputs share timestamps and a $518\!\times\!350$ front-view canvas. OpenDWM generates multiple views; we score the front camera. Cosmos3-Nano uses map and actor-box controls rendered with Cosmos-Drive-Dreams~\citep{cosmos_drive_dreams}. DGGT direct uses observed RGB; the tokenizer reference additionally compresses and reconstructs the DGGT state.

\textbf{Scene captions.} MiniMax-M3 writes one caption per clip offline from its ten reference frames: an 80--110-word paragraph on roads, surroundings, visible actors, and lighting/weather, omitting uncertain details. All generative methods receive the same caption through their native text interfaces, with Cosmos3 prompt upsampling disabled, and none receives the reference frames. The captions contain appearance details that the controls do not specify; for example, 158 of the 404 captions name a vehicle's colour. The reduced prompts of Tab.~\ref{tab:reduced_prompts} keep only the first sentence without actors, colours, sign text, signal states, or landmarks, leaving scene type, sky, weather, time of day, and lighting (15 words on average, versus 105).

\textbf{Baseline availability.} At the submission deadline, WorldSplat provides nuScenes training/inference code, but its stage checkpoints remain listed as ``Coming soon.'' ScenDi's project page provides neither model code nor checkpoints. CVD-STORM links OpenDWM's released video models, but its Gaussian-decoder weights and inference configuration are not listed.

\textbf{Metric RGB--3D consistency.}
\label{app:rgb_depth_protocol}
Following CVD-STORM~\citep{cvdstorm} and WorldSplat~\citep{worldsplat}, we define metric RGB--3D consistency as agreement between rendered Gaussian optical-axis depth and frozen DA2 Metric VKITTI-Large pseudo-depth inferred from the same RGB, with both expressed in metres. AbsRel and $\delta_1$ use valid Gaussian--DA2 pairs; coverage is their fraction of the non-sky, valid pseudo-depth domain. DriveReGen multiplies depth by its generated scale, learned from training LiDAR calibration targets; InfiniCube outputs native metres. Video-to-DGGT baselines and reconstruction references use the scale ratio between reconstructed and requested camera trajectories, retained throughout evaluation. These scores compare complete pipelines, including generation and scale estimation.

\textbf{Robustness to the depth estimator.}
\label{app:da3_check}
To test whether this comparison depends on DA2, we repeat the protocol with DA3 Metric-Large~\citep{depthanything3}. On the real images, DA3 is closer to raw LiDAR than DA2, with AbsRel $0.107$ versus $0.141$ without scale fitting. Under DA3, DriveReGen leads all three metrics (Tab.~\ref{tab:da3_consistency}). Its AbsRel is $35$--$70\%$ lower than those of the baselines, and its $\delta_1$ is $17.6$--$36.2$ percentage points higher. Under DA2, the AbsRel reductions are $31$--$66\%$ (Tab.~\ref{tab:generation}), so the stronger estimator slightly widens our lead.

\begin{table}[!t]

  \setlength{\abovecaptionskip}{0pt}
  \setlength{\belowcaptionskip}{6pt}
  \caption{Metric RGB--3D consistency with DA3 in place of DA2. DriveReGen leads all metrics, with $35\%$ lower AbsRel than the strongest baseline, InfiniCube.}
  \label{tab:da3_consistency}
  \centering\small
  \begin{tabular}{lccc}
    \toprule
    Method & AbsRel$\downarrow$ & $\delta_1\uparrow$ & Cov. (\%)$\uparrow$ \\
    \midrule
    InfiniCube & 0.1903 & 0.6840 & 99.764 \\
    OpenDWM + DGGT & 0.2614 & 0.6034 & 99.968 \\
    Cosmos3 + DGGT & 0.4181 & 0.4984 & 99.983 \\
    \textbf{DriveReGen (Ours)} & \textbf{0.1241} & \textbf{0.8601} & \textbf{99.984} \\
    \bottomrule
  \end{tabular}
\end{table}

\textbf{Layout control.} (1) For \emph{HD-map control}, we score PersFormer against Waymo road lines/edges, not centerlines. Hungarian matching uses distance/coverage thresholds of $1.5$\,m and $0.75$. F1/recall pool all-frame counts, including empty-GT false positives. X-error averages $0$--$40$\,m matched errors $\leq5$\,m. Waymo maps lack image-specific visibility and have denser boundaries; F1 is low even on real images ($16.14\%$), so absolute F1 depends on the evaluation protocol. (2) For \emph{actor control}, we score PGD detections within $30$\,m, since more distant actors occupy too few pixels for reliable position and pose evaluation. G-LET-mAP averages raw-score LET-3D-AP over vehicles, pedestrians, and cyclists. InfiniCube reports vehicle-only metrics as its official pipeline supports only vehicle control. Within $30$\,m, the full three-class evaluation contains $10{,}781$ ground-truth actor boxes; the vehicle-only subset contains $7{,}387$. Recall and pose errors follow the same PGD matching protocol for all methods. All methods share preprocessing and retain empty layouts for false-positive evaluation.

\textbf{Camera offsets.}
\label{app:offset_scoring}
For Tab.~\ref{tab:off_trajectory}, we reuse the full physical-$K$ export defined in App.~\ref{app:calibration}. Scenes stay fixed across offsets; PersFormer uses each method's rendering $K$. Relative poses and first-camera alignment map predictions into the source ground frame. We average left/right scores; $\Delta$FID subtracts each method's zero-offset FID, using the same original-view real images.

\textbf{Training ablations.}
\label{app:training_ablation_protocol}
\emph{Fixed units} uses training-set scale and decoder-FOV constants throughout training and inference. \emph{Fixed S2 $\gamma$} uses these constants only for Stage 2 layout encoding during training and sampling, retaining Full's 3D inputs and adapters. Calibration prediction and supervision remain active, and decoding uses generated calibration. All other training and evaluation settings match Full. Full and \emph{Fixed S2 $\gamma$} retain the same joint generator; their difference is whether Stage 2 sees the scene-specific calibration used in decoding. \emph{w/o HDS} removes all three terms in Eq.~\ref{eq:hds}. The HDS variants add supervision cumulatively: {\emph{+ RGB}} uses only the requested-view image term, {\emph{+ Geometry}} adds geometry supervision to the RGB loss, and {\emph{+ Feature} (Full)} also adds feature supervision. All four settings keep the flow and auxiliary objectives, including direct calibration and sky supervision. Retained HDS terms use Full's loss weights and gradient paths, with the same training updates and evaluation settings on the shared 404-clip benchmark.

\textbf{Calibration ablations.} Tabs.~\ref{tab:calibration} and~\ref{tab:calibration_placement_full} hold the model and sampled scene latents fixed. \emph{Fixed scale} uses the training-set scale $s_0=28.136$ metres per reconstruction unit with generated FOVs. \emph{Fixed FOV} uses $36.13^\circ$ horizontally and $25.85^\circ$ vertically, from training-set means of $\log\tan(\phi/2)$ with equal scene weights, retaining the principal point. In Tab.~\ref{tab:calibration}, \emph{Physical $K$ for decoding} rebuilds Gaussian centres and rerenders the scene and sky with requested intrinsics and generated scale. In Tab.~\ref{tab:calibration_placement_full}, Fixed FOV constructs centres and renders with its constants. The physical-$K$ export rows convert centres alone or centres and covariances in their source cameras, retaining generated scale and temporal fusion. PersFormer and PGD use requested physical $K$ throughout.

For reference calibration, we measure log-scale and decoder FOV errors against references from real-video DGGT reconstruction: scale is calibrated with LiDAR, and FOV comes from DGGT's camera head. For RGB--depth consistency, we compare each setting's Gaussian depth with DA2 predictions from its own rendered RGB while retaining that setting's scale.

\begin{table}[!t]
  \setlength{\belowcaptionskip}{5pt}
  \caption{Calibration and physical-$K$ export for requested-view layout control. Native uses generated FOVs; Fixed FOV uses training-set constants. Both physical-$K$ exports retain generated scale and temporal fusion. Converting centres and covariances improves lane and actor detection and reduces lateral error relative to Native in the requested camera view.}
  \label{tab:calibration_placement_full}
  \centering
    \small
    \setlength{\tabcolsep}{3pt}
  \begin{tabular*}{\linewidth}{@{\extracolsep{\fill}}lccccccc@{}}
    \toprule
    \multirow{2}{*}[-2pt]{Setting} & \multicolumn{3}{c}{HD map (lane detection)} & \multicolumn{4}{c}{Track (actor detection)} \\
    \cmidrule(lr){2-4}\cmidrule(lr){5-8}
    & F1 $\uparrow$ & R $\uparrow$ & X-Err $\downarrow$ & mAP$\uparrow$ & R$\uparrow$ & ATE $\downarrow$ & AOE $\downarrow$ \\
    \midrule
    Native & 12.08 & 7.22 & 0.713 & 0.1202 & 0.3448 & \textbf{0.7680} & 0.3321 \\
    Fixed FOV & 11.21 & 6.63 & 0.720 & 0.1077 & 0.3130 & 0.7803 & 0.3403 \\
    Centres only & \textbf{12.55} & \textbf{7.54} & 0.716 & 0.0976 & 0.2888 & 0.7904 & \textbf{0.3183} \\
    Centres + covariances & 12.43 & 7.44 & \textbf{0.707} & \textbf{0.1251} & \textbf{0.3582} & 0.7682 & 0.3389 \\
    \bottomrule
  \end{tabular*}

\end{table}

\begin{table}[!t]
  \setlength{\belowcaptionskip}{5pt}
  \caption{Visual quality against video generators. Method labels indicate videos before DGGT reconstruction (video) or Gaussian renderings (3D). DriveReGen achieves the lowest FID and FVD while retaining text alignment, showing its visual-quality advantage holds against the video outputs.}
  \label{tab:video_quality}
  \centering
    \small
  \begin{tabular}{lccc}
    \toprule
    Method & FID$\downarrow$ & FVD$\downarrow$ & CLIP-T$\uparrow$ \\
    \midrule
    InfiniCube (3D) & 59.74 & 621.18 & 30.76 \\
    OpenDWM (video) & \underline{44.74} & \underline{369.32} & \textbf{31.38} \\
    Cosmos3 (video) & 60.92 & 725.90 & 30.41 \\
    \textbf{DriveReGen (Ours, 3D)} & \textbf{37.15} & \textbf{260.77} & \underline{31.13} \\
    \bottomrule
  \end{tabular}

\end{table}

\textbf{Inference cost.}
\label{app:inference_cost}
On a single NVIDIA A800, DriveReGen's native 10-frame generation averages $142.10$\,s with $19.12$\,GiB peak GPU memory, versus $419.66$\,s and $38.42$\,GiB for InfiniCube Vehicle v1's native Gaussian generation. DriveReGen is $2.95\times$ faster with $50.2\%$ lower peak memory.

InfiniCube uses three sequential stages (mean time / peak memory: voxel diffusion, $189.88$\,s / $21.02$\,GiB; guidance and Wan-14B video generation, $209.86$\,s / $38.42$\,GiB; Gaussian reconstruction, $19.92$\,s / $11.55$\,GiB). Pipeline peak memory is the maximum across stages, reached during Wan generation. Rendering the centre and offset trajectories adds $29.94$\,s with $1.89$\,GiB peak memory, bringing total time to $449.60$\,s per clip.

\subsection{Calibration Ablations and Requested-View Placement}
\label{app:calibration_placement}

Generated FOVs improve layout alignment over fixed FOVs (Tab.~\ref{tab:calibration_placement_full}). Full physical-$K$ export further improves lane F1/recall and actor mAP/recall over Native, while reducing X-error from $0.713$ to $0.707$\,m; ATE is nearly unchanged and AOE slightly higher. Adding covariance conversion raises actor mAP from $0.0976$ to $0.1251$ and recall from $0.2888$ to $0.3582$.

\subsection{LiDAR Depth Evaluation Protocol}
\label{app:lidar_road_depth}
For Tab.~\ref{tab:lidar_road_depth}, LiDAR is projected with physical intrinsics and axial depth is evaluated on layout-controlled road and actor pixels. Both decoder-$K$ rows retain $\mathbf K^{\mathrm{rec}}$. Fixed scale rescales camera translations by $\widehat s/s_0$ and multiplies rerendered depth by $s_0$. Physical-$K$ export follows App.~\ref{app:calibration}, dividing rebased metric translations by $\widehat s$ and multiplying rendered depth by $\widehat s$. The DGGT-paired baselines and the observed-video references use the trajectory-ratio scale of Sec.~\ref{sec:experimental_setup}. All methods share reference pixels selected independently of predictions and the same validity rule: finite positive depth and finite rendered alpha $\geq10^{-4}$. AbsRel/RMSE use each method's valid predictions; $\delta_1$ uses all reference pixels and counts invalid predictions as failures. Empty reference support gives N/A. With nonempty support but no valid prediction, AbsRel/RMSE are N/A and $\delta_1=0$. Available values are averaged over frames, then clips and scenes.

\begin{figure}[!t]
  \centering
  \includegraphics[width=\linewidth]{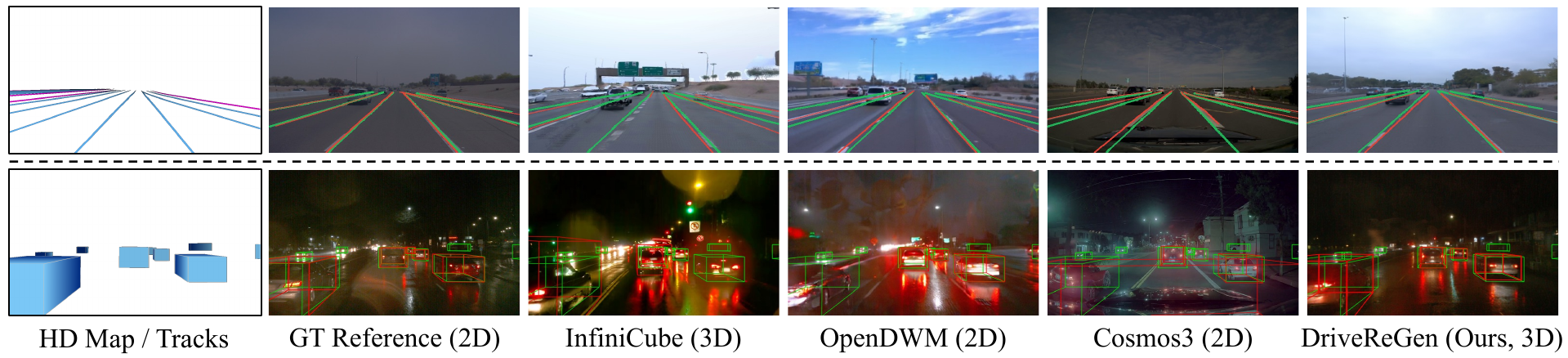}
  \caption{HD-map and track control. Top: lane detections; bottom: actor detections. Green marks projected Waymo ground truth; red marks predictions. OpenDWM and Cosmos3 use original videos (2D), whose layout scores exceed those after DGGT reconstruction (Tabs.~\ref{tab:video_placement} and~\ref{tab:placement}). DriveReGen retains comparable alignment to OpenDWM while producing a renderable 3D scene.}
  \label{fig:layout_control}
\end{figure}

\begin{table}[!t]
  \setlength{\belowcaptionskip}{5pt}
  \caption{Layout control against original video outputs. Video rows precede DGGT reconstruction; 3D rows use Gaussian renderings. $^\dagger$Vehicle-only actor metrics, excluded from actor rankings. $^\ddagger$Real-image reference. DriveReGen has slightly higher lane F1 and actor mAP than OpenDWM, while also producing Gaussians, depth, and dynamic maps.}
  \label{tab:video_placement}
  \centering
    \small
  \begin{tabular*}{\linewidth}{@{\extracolsep{\fill}}lccccccc@{}}
    \toprule
    \multirow{2}{*}[-2pt]{Method} & \multicolumn{3}{c}{HD map (lane detection)} & \multicolumn{4}{c}{Track (actor detection)} \\
    \cmidrule(lr){2-4}\cmidrule(lr){5-8}
    & F1$\uparrow$ & R$\uparrow$ & X-Err$\downarrow$ & mAP$\uparrow$ & R$\uparrow$ & ATE$\downarrow$ & AOE$\downarrow$ \\
    \midrule
    InfiniCube (3D)$^\dagger$ & 8.66 & 5.05 & 0.808 & 0.0945 & 0.1822 & 0.8179 & 0.3472 \\
    OpenDWM (video) & \underline{11.37} & \underline{6.81} & \underline{0.732} & \underline{0.1144} & \underline{0.3329} & \underline{0.7877} & \underline{0.3458} \\
    Cosmos3 (video) & 10.85 & 6.27 & 0.785 & 0.0656 & 0.1955 & 0.8553 & 0.3669 \\
    \textbf{DriveReGen (Ours, 3D)} & \textbf{12.43} & \textbf{7.44} & \textbf{0.707} & \textbf{0.1251} & \textbf{0.3582} & \textbf{0.7682} & \textbf{0.3389} \\
    \midrule
    Real images$^\ddagger$ & 16.14 & 9.80 & 0.702 & 0.1957 & 0.4616 & 0.7310 & 0.1689 \\
    \bottomrule
  \end{tabular*}

\end{table}

\begin{table}[!t]
  \setlength{\belowcaptionskip}{5pt}
  \caption{Vehicle-only actor detection under the InfiniCube-aligned protocol, which omits pedestrians and cyclists. OpenDWM and Cosmos3 use original videos; InfiniCube and DriveReGen use Gaussian renderings. DriveReGen has slightly better detection and pose scores than OpenDWM while additionally providing an explicit 3D scene.}
  \label{tab:vehicle_only_actor}
  \centering
    \small
  \begin{tabular}{lcccc}
    \toprule
    Method & mAP$\uparrow$ & R$\uparrow$ & ATE (m)$\downarrow$ & AOE (rad)$\downarrow$ \\
    \midrule
    InfiniCube (3D) & 0.0945 & 0.1822 & 0.8179 & 0.3472 \\
    OpenDWM (video) & \underline{0.3346} & \underline{0.4526} & \underline{0.7525} & \underline{0.2578} \\
    Cosmos3 (video) & 0.1880 & 0.2686 & 0.8386 & 0.3200 \\
    \textbf{DriveReGen (Ours, 3D)} & \textbf{0.3504} & \textbf{0.4846} & \textbf{0.7415} & \textbf{0.2523} \\
    \bottomrule
  \end{tabular}

\end{table}

\begin{figure}[!t]
  \centering
  \includegraphics[width=0.94\linewidth,trim=8bp 17bp 3bp 7bp,clip]{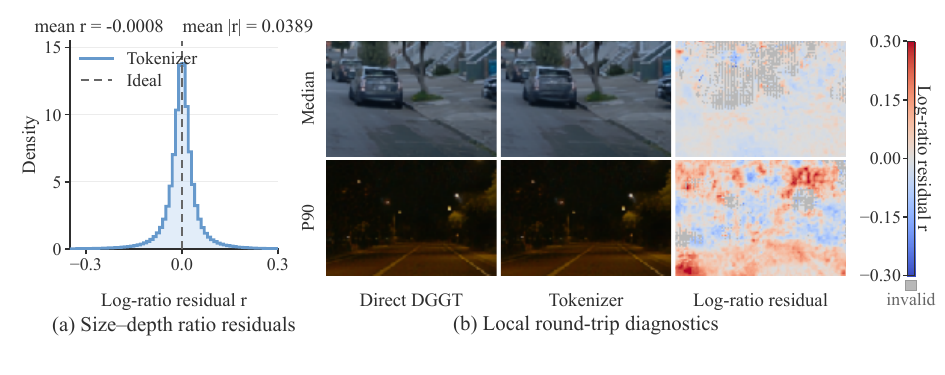}
  \caption{Size--depth preservation after tokenizer compression. \textbf{(a)} Scene-balanced residuals concentrate near zero. \textbf{(b)} Median and P90 are medium-error and high-error examples, near the 50th and 90th percentiles of scene mean $|r|$. Renderings remain similar; the third column maps local ratio residuals. Positive residuals mean that round-trip splats are larger relative to depth than Direct DGGT; negative residuals mean that they are smaller. Grey marks invalid support.}
  \label{fig:tokenizer_ratio_preservation}
\end{figure}

\subsection{Comparison with Video Generators}
\label{app:video_quality}

\textbf{Visual quality.} We compare our Gaussian renderings with the original OpenDWM and Cosmos3 videos before DGGT reconstruction. Tab.~\ref{tab:video_quality} uses the same 404 clips, timestamps, and quality metrics as Tab.~\ref{tab:generation}. DriveReGen achieves the lowest FID and FVD: compared with OpenDWM, FID decreases from 44.74 to 37.15 and FVD from 369.32 to 260.77. CLIP-T is similar (31.13 vs.\ 31.38).

\textbf{Layout control.} Tab.~\ref{tab:video_placement} compares layout control using the protocol of Tab.~\ref{tab:placement}. Layout scores are close to OpenDWM's, with small improvements: lane F1 is $12.43\%$ versus $11.37\%$, and actor mAP is $0.1251$ versus $0.1144$. ATE measures position errors on matched detections: $0.7682$\,m for DriveReGen versus $0.7877$\,m for OpenDWM. Compared with these original videos, DriveReGen also provides renderable 3D Gaussians, depth maps, and dynamic maps without reconstructing generated video, enabling re-rendering of the same scene from shifted cameras. Under the InfiniCube-aligned vehicle-only protocol (Tab.~\ref{tab:vehicle_only_actor}), our mAP/recall is $0.3504/0.4846$ versus InfiniCube's $0.0945/0.1822$.

\begin{figure}[!t]
  \centering
  \includegraphics[width=0.94\linewidth]{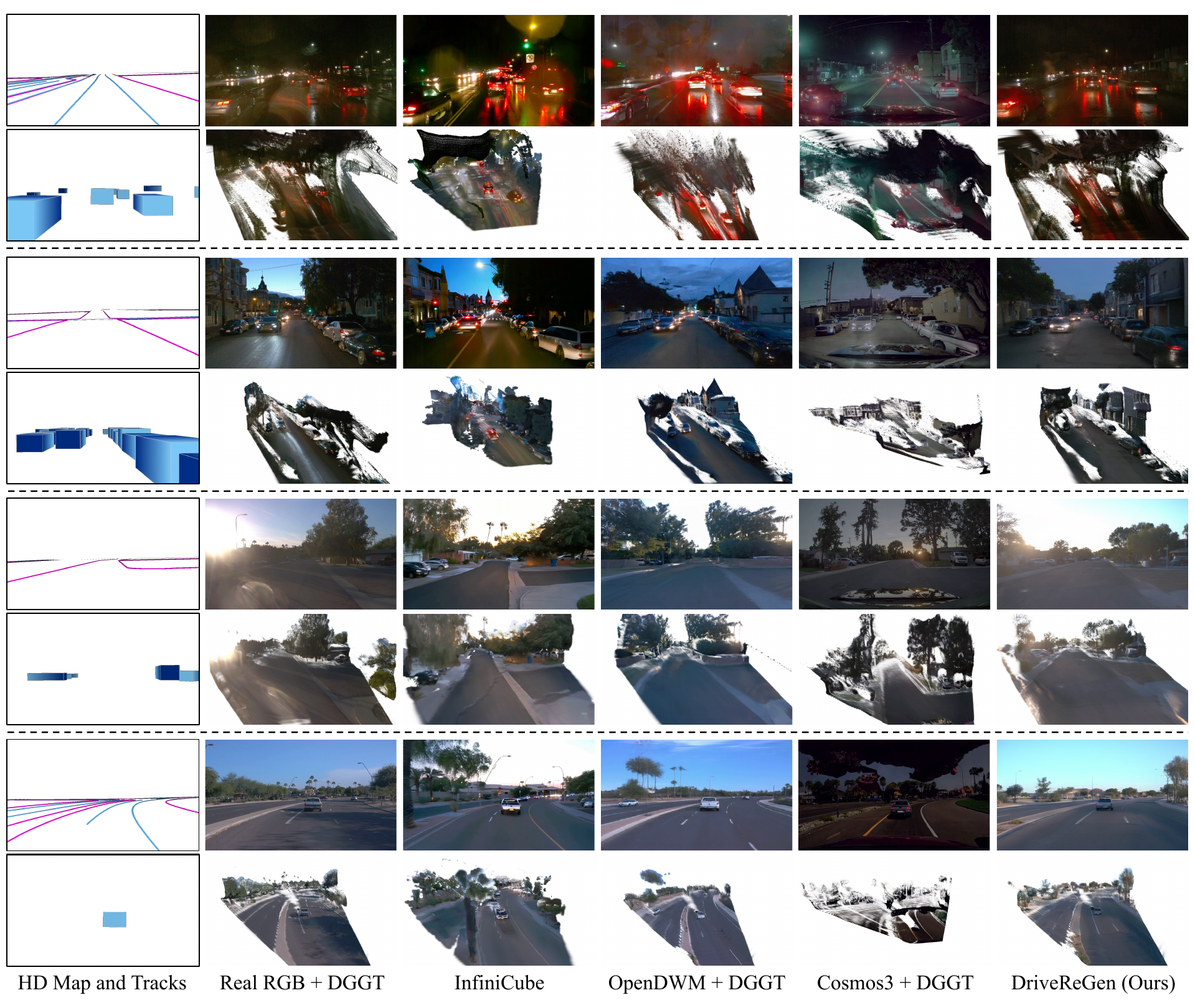}
  \caption{Additional qualitative comparisons. Each scene shows RGB results above and Gaussian renderings below. Gaussians below real RGB are reconstructed by DGGT and shown only as visual references. DriveReGen preserves visual quality and geometry even on a rainy night, while maintaining requested vehicle headings, prompt-aligned backlighting, and plausible vehicle sizes.}
  \label{fig:additional_scene_comparison}
\end{figure}

\subsection{Tokenizer Fidelity}
\label{app:additional_analysis}
\label{app:tokenizer_fidelity}
We assess size--depth preservation using $r=\log(\rho_{\mathrm{RT}}/\rho_{\mathrm{Direct}})$, where $\rho$ is the geometric mean of Gaussian axis scales divided by depth. We use 100 scenes from the tokenizer's validation partition, one 12-frame clip per scene, with shared frozen heads and cameras and no scale fitting.

We compare tokenizers trained without and with size--depth consistency and depth-bias supervision. The paired ratio increases from $0.7964$ to $0.99985$ (ideal: $1$), using exponentiated hierarchical medians of $r$. This comparison evaluates the joint effect of size--depth consistency and depth-bias supervision. Tab.~\ref{tab:generation} shows high rendering quality and similar RGB--3D consistency after the tokenizer round trip; we further inspect its size--depth residuals and local renderings in Fig.~\ref{fig:tokenizer_ratio_preservation}. Panel (a) shows close size--depth agreement with Direct DGGT (mean $r=-0.0008$; mean $|r|=0.0389$). The selected crops also retain similar RGB appearance at both Median and P90.

\textbf{Latent width.}
\label{app:latent_width}
The latent keeps the width of one DGGT token stream, $C=1{,}024$. To assess decoding robustness in the trained model, we project generated latents onto the top-$k$ principal directions fitted on 200 training scenes. We map the projections back to 1,024 dimensions and decode them with the same frozen tokenizer decoder and DGGT heads. With $k=512$, the renders match those of the full latent at $62.75$\,dB PSNR with unchanged FID; they stay close at $k=256$ and show larger differences at $k=128$ (Tab.~\ref{tab:latent_width}).

\begin{table}[!t]

  \setlength{\belowcaptionskip}{5pt}
  \caption{Decoding generated latents after post-training PCA truncation with the model fixed. PSNR, LPIPS, and depth AbsRel compare each truncated decode with the full-latent decode of the same sample; $\Delta$FID is the change from the full latent. Retaining half of the principal directions closely preserves the full decode.}
  \label{tab:latent_width}
  \centering
    \small
  \begin{tabular}{lcccc}
    \toprule
    Kept directions $k$ & PSNR (dB)$\uparrow$ & LPIPS$\downarrow$ & Depth AbsRel$\downarrow$ & $\Delta$FID \\
    \midrule
    512 & 62.75 & 0.0001 & 0.0001 & $+0.00$ \\
    256 & 39.76 & 0.0100 & 0.0119 & $-0.16$ \\
    128 & 28.68 & 0.0816 & 0.0377 & $+6.56$ \\
    \bottomrule
  \end{tabular}
\end{table}

\begin{figure}[!t]
  \centering
  \includegraphics[width=\linewidth]{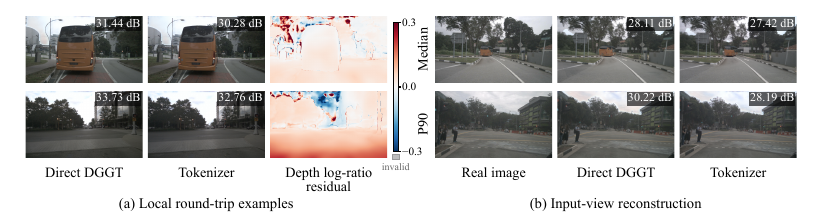}
  \caption{Frozen transfer to nuScenes. Without fine-tuning, the Waymo-trained DGGT and tokenizer reconstruct nuScenes input views at similar quality (mean PSNR $26.16$ versus $26.06$\,dB over 100 clips). \textbf{(a)} Two examples with the depth log-ratio residual between the tokenizer round trip and Direct DGGT; grey marks invalid support. \textbf{(b)} Real images and reconstructions for scenes at the 50th (Median) and 90th (P90) percentiles of the PSNR drop from Direct DGGT to the tokenizer.}
  \label{fig:nusc_roundtrip}
\end{figure}

\textbf{Frozen transfer to nuScenes.}
\label{app:nusc_transfer}
We test whether the reconstruction space carries over to another dataset without adapting DGGT or the tokenizer. DGGT is trained only on Waymo; without fine-tuning, it reaches $25.31$\,dB PSNR on nuScenes~\citep{nuscenes} and $26.34$\,dB on Argoverse2, close to the $26.63$ and $26.96$\,dB obtained when trained on each dataset~\citep{dggt}. We pass 100 nuScenes validation clips from 100 scenes, each with 10 front-view frames, through the frozen DGGT and our Waymo-trained tokenizer. At the input views, the tokenizer round trip reaches $26.06$\,dB PSNR versus $26.16$\,dB for Direct DGGT, and LPIPS changes by $-0.004$ (Fig.~\ref{fig:nusc_roundtrip}). This check measures input-view reconstruction and indicates that the frozen DGGT and tokenizer can supply training targets on nuScenes.

\subsection{Additional Qualitative Comparisons}
\label{app:qualitative_results}

Fig.~\ref{fig:additional_scene_comparison} presents four additional visual comparisons. In the first, DriveReGen retains visual quality and coherent geometry even in nighttime rain. In the second scene, InfiniCube produces incorrect vehicle headings, while OpenDWM + DGGT shows blurred vehicle details. DriveReGen follows the requested headings. Its second stage of layout control explicitly encodes the eight ordered corners of each actor's 3D box, providing orientation and size cues to the denoising decoder. In the third scene, DriveReGen reproduces the prompt-specified backlighting. In the fourth scene, our vehicles have plausible sizes and fit naturally into the scene, while Cosmos3 generates a corrupted video.

\begin{figure}[!t]
  \centering
  \includegraphics[width=\linewidth]{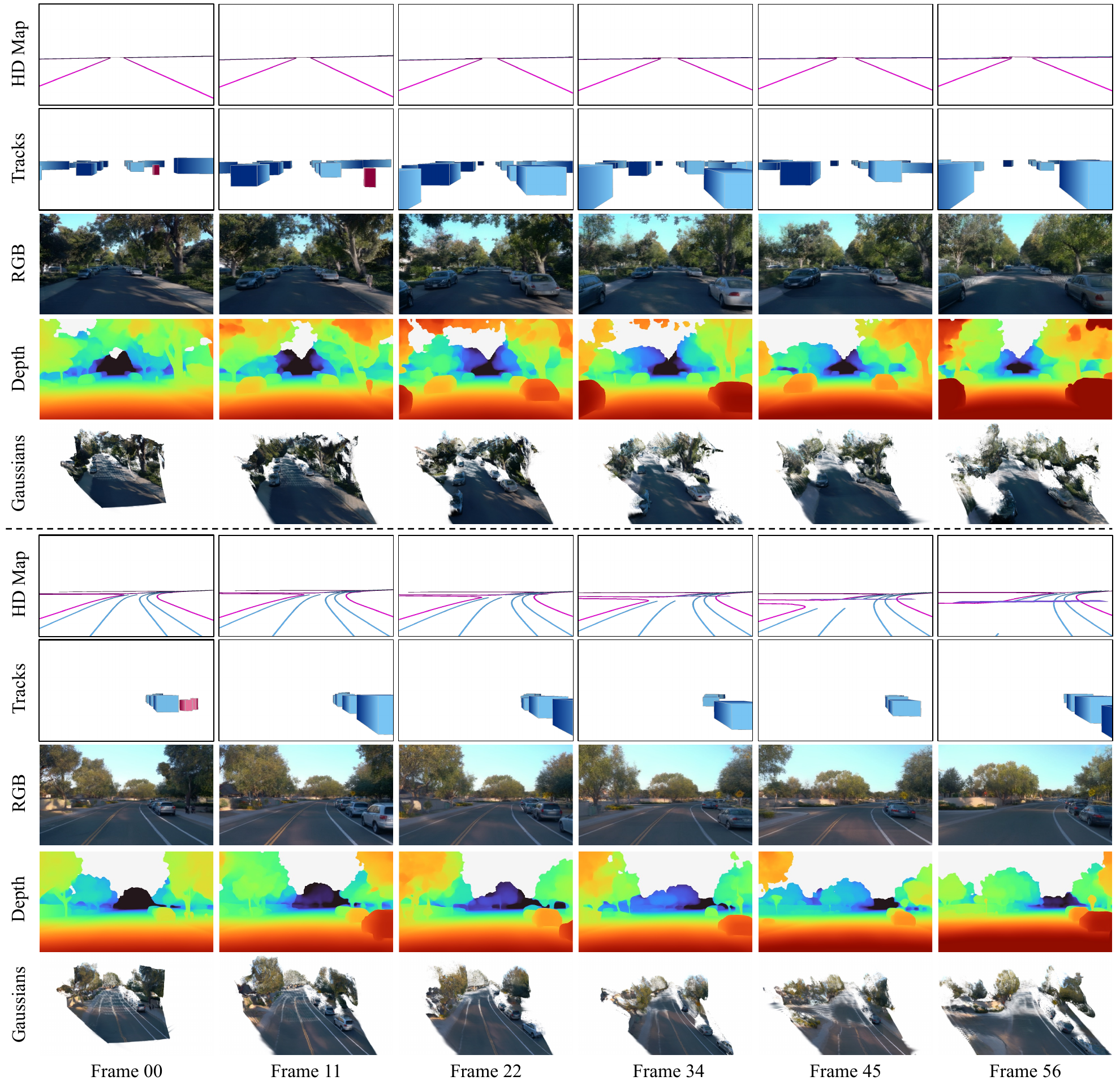}
  \caption{Long-video inference with sliding windows. Each example spans 57 frames; rows contain the HD map, actor tracks, RGB renderings, predicted depth maps, and Gaussian scene renderings at matching timestamps. DriveReGen maintains coherent road geometry and vehicle appearance across the 57-frame sequences, extending generation beyond its 10-frame training window.}
  \label{fig:long_video}
\end{figure}

\subsection{Long-Video Inference}
\label{app:long_video}

We extend inference beyond the 10-frame training window using overlapping 10-frame windows with shared calibration and sky (App.~\ref{app:sliding_windows}).

Fig.~\ref{fig:long_video} shows 57-frame tree-lined street and curved-road sequences, with RGB, depth and Gaussian views at multiple timestamps. On a single NVIDIA A800, 57-frame inference averages $1258$\,s, with peak GPU memory similar to that of 29-frame inference.

We compare DriveReGen with InfiniCube on the validation benchmark, extended to 29 frames, using the metrics in Tab.~\ref{tab:generation}. DriveReGen achieves FID/FVD of $39.96/242.44$ versus $57.58/684.07$ and CLIP-T of $30.99$ versus $30.85$. For metric RGB--3D consistency, AbsRel is $0.1765$ versus $0.2502$, $\delta_1$ is $0.7277$ versus $0.6307$, and coverage is $99.996\%$ versus $99.596\%$. On an NVIDIA A800, 29-frame inference averages $583.36$\,s, with an observed peak GPU memory of $22.73$\,GiB.

To assess road layout and metric geometry over time, we further score lane F1 and LiDAR AbsRel on the same 29-frame clips (Tab.~\ref{tab:long_video_windows}). Generation length stays at 29 frames, and we report all frames and three windows of each clip. DriveReGen has higher lane F1 and lower LiDAR AbsRel than InfiniCube in every window. Lane F1 decreases toward the end for both methods, from $17.79\%$ to $14.33\%$ for DriveReGen and from $13.43\%$ to $10.29\%$ for InfiniCube. DriveReGen's LiDAR AbsRel does not increase from the first window to the last ($0.1928$ versus $0.1805$).

\begin{table}[!t]

  \setlength{\belowcaptionskip}{5pt}
  \caption{Within-clip analysis of 29-frame generation. Each row scores a frame window of the same jointly generated 29-frame clips; lane F1 uses road lines and LiDAR AbsRel uses all LiDAR pixels in the frame. DriveReGen leads InfiniCube in every window.}
  \label{tab:long_video_windows}
  \centering
    \small
  \begin{tabular}{lcccc}
    \toprule
    \multirow{2}{*}[-2pt]{Frames} & \multicolumn{2}{c}{Lane F1 (\%)$\uparrow$} & \multicolumn{2}{c}{LiDAR AbsRel$\downarrow$} \\
    \cmidrule(lr){2-3}\cmidrule(lr){4-5}
    & InfiniCube & \textbf{Ours} & InfiniCube & \textbf{Ours} \\
    \midrule
    0--28 (all) & 12.26 & \textbf{16.24} & 0.2233 & \textbf{0.1824} \\
    \midrule
    0--9 & 13.43 & \textbf{17.79} & 0.2224 & \textbf{0.1928} \\
    10--19 & 12.78 & \textbf{16.41} & 0.2208 & \textbf{0.1736} \\
    20--28 & 10.29 & \textbf{14.33} & 0.2270 & \textbf{0.1805} \\
    \bottomrule
  \end{tabular}
\end{table}

\subsection{Larger Camera Shifts and Trajectory Types}
\label{app:larger_shifts}

\textbf{Larger and forward shifts.} We extend Tab.~\ref{tab:off_trajectory} to $\pm6$\,m lateral and $+4$\,m forward shifts of the same fixed Gaussian scenes (Tab.~\ref{tab:larger_shifts}). The lateral columns follow the rendering and lane protocol of Tab.~\ref{tab:off_trajectory} and average both sides. The forward lane metrics are scored on the road region that every method shows at both $0$ and $+4$\,m, so they are not comparable with the lateral columns. FVD compares full-frame renders at the shifted view with the original-view real videos of Tab.~\ref{tab:generation}. At $\pm6$\,m, DriveReGen reaches $3.14\%$ lane F1 versus at most $1.13\%$ for the baselines, with the lowest X-error and FVD. Moving $4$\,m forward lowers its lane F1 by $0.13$ points, compared with $1.39$ and $1.54$ points for OpenDWM + DGGT and Cosmos3 + DGGT, and its X-error and FVD remain the lowest.

\begin{table}[!t]

  \setlength{\belowcaptionskip}{5pt}
  \caption{Larger camera shifts of fixed Gaussian scenes. $\Delta$F1 is the lane F1 change from the zero-shift view in percentage points, scored on the same road region. DriveReGen keeps the best lane alignment and video quality under both shifts.}
  \label{tab:larger_shifts}
  \centering
    \small
    \setlength{\tabcolsep}{4pt}
  \begin{tabular*}{\linewidth}{@{\extracolsep{\fill}}lccccccc@{}}
    \toprule
    \multirow{2}{*}[-2pt]{Method} & \multicolumn{3}{c}{Lateral camera shift: $\pm6$\,m} & \multicolumn{4}{c}{Forward camera shift: $+4$\,m} \\
    \cmidrule(lr){2-4}\cmidrule(lr){5-8}
    & F1$\uparrow$ & X-Err$\downarrow$ & FVD$\downarrow$ & F1$\uparrow$ & $\Delta$F1 & X-Err$\downarrow$ & FVD$\downarrow$ \\
    \midrule
    InfiniCube & \underline{1.13} & \underline{1.090} & \underline{1337.92} & 9.94 & $-0.34$ & 0.824 & 677.74 \\
    OpenDWM + DGGT & 0.78 & 1.138 & 1536.73 & 12.08 & $-1.39$ & \underline{0.737} & \underline{411.65} \\
    Cosmos3 + DGGT & 0.45 & 1.178 & 2235.30 & \underline{12.18} & $-1.54$ & 0.769 & 788.99 \\
    \textbf{DriveReGen (Ours)} & \textbf{3.14} & \textbf{0.924} & \textbf{1038.26} & \textbf{17.16} & $-0.13$ & \textbf{0.704} & \textbf{281.40} \\
    \bottomrule
  \end{tabular*}
\end{table}

\textbf{Trajectory types.} The benchmark follows the trajectory mix of the validation split: 268 straight, 20 turning, and 116 slow or stopped clips. Slow or stopped clips have under $2$\,m of ego displacement, and turning clips change heading by at least $5^\circ$. We compare AbsRel over all LiDAR pixels in the frame within each group. DriveReGen has the lowest AbsRel on straight clips ($0.169$ versus $0.217$--$0.449$ for the baselines) and on turning clips ($0.189$ versus $0.252$--$0.372$). On slow or stopped clips, where the DGGT-paired baselines lack the ego motion needed for scale, it is close to InfiniCube ($0.203$ versus $0.214$).

\textbf{Lighting and weather.} With clips grouped by caption keywords, DriveReGen also has the lowest AbsRel at night, dusk, or dawn (92 clips; $0.177$ versus $0.222$--$0.406$) and in rain (10 clips; $0.277$ versus $0.371$--$0.530$).

\subsection{Sampling Variability and Paired Tests}
\label{app:statistics}

\textbf{Seeds.} Tabs.~\ref{tab:generation}--\ref{tab:off_trajectory} evaluate one sample per clip and method. We regenerate all 404 clips of DriveReGen with two additional seeds and retain the baseline samples (Tab.~\ref{tab:seeds}). The standard deviations across seeds are $0.13$ FID, $5.9$ FVD, $0.14$ lane F1 points, and $0.004$ actor mAP, against margins of $15.6$, $150$, $1.35$ points, and $0.014$ over the strongest baseline, OpenDWM + DGGT. Every seed outperforms this baseline on all four metrics.

\begin{table}[!t]

  \setlength{\belowcaptionskip}{5pt}
  \caption{Sampling seeds of DriveReGen on the 404 benchmark clips. Seed 1 is the sample set of Tabs.~\ref{tab:generation} and~\ref{tab:placement}. Every seed outperforms the strongest baseline on all four metrics.}
  \label{tab:seeds}
  \centering
    \small
  \begin{tabular}{lcccc}
    \toprule
    Run & FID$\downarrow$ & FVD$\downarrow$ & Lane F1 (\%)$\uparrow$ & Actor mAP$\uparrow$ \\
    \midrule
    Seed 1 & 37.15 & 260.77 & 12.43 & 0.125 \\
    Seed 2 & 36.96 & 259.70 & 12.16 & 0.119 \\
    Seed 3 & 36.89 & 249.98 & 12.26 & 0.126 \\
    Mean $\pm$ std & $37.00\pm0.13$ & $256.8\pm5.9$ & $12.28\pm0.14$ & $0.123\pm0.004$ \\
    \midrule
    OpenDWM + DGGT & 52.72 & 410.66 & 11.08 & 0.111 \\
    \bottomrule
  \end{tabular}
\end{table}

\textbf{Scene-level paired tests.} The two clips of a scene are not independent, so we resample or permute whole scenes and keep their clips together (Tab.~\ref{tab:paired_tests}). FID and FVD use two-sided scene permutation tests with 1,000 and 2,000 permutations; the other metrics use $95\%$ intervals from 10,000 paired scene bootstraps. FID and FVD are lower than those of every baseline ($p\le0.001$). The intervals reported in Tab.~\ref{tab:paired_tests} exclude zero against every baseline for lane F1 at $0$, $2$, and $4$\,m, for road and actor LiDAR AbsRel, and for actor recall. The separate all-clips LiDAR AbsRel comparison with InfiniCube, which includes static-ego clips, has an interval of $-0.016$ $[-0.033,+0.0003]$ and includes zero.

\begin{table}[!t]

  \setlength{\belowcaptionskip}{5pt}
  \caption{DriveReGen minus each baseline, with scene-level paired statistics: permutation $p$-values for FID/FVD and $95\%$ bootstrap intervals otherwise. Lane F1 differences are in percentage points; LiDAR AbsRel covers roads and actors on clips with ego motion. $^\dagger$Vehicles only, as InfiniCube controls only vehicles. The intervals reported in this table exclude zero.}
  \label{tab:paired_tests}
  \centering
    \small
    \setlength{\tabcolsep}{0pt}
  \begin{tabular}{@{}l@{\hspace{9pt}}r@{\hspace{4pt}}l@{\hspace{9pt}}r@{\hspace{4pt}}l@{\hspace{9pt}}r@{\hspace{4pt}}l@{}}
    \toprule
    Metric & \multicolumn{2}{c}{vs.\ InfiniCube} & \multicolumn{2}{c}{vs.\ OpenDWM + DGGT} & \multicolumn{2}{c}{vs.\ Cosmos3 + DGGT} \\
    \midrule
    FID$\downarrow$ & $-22.6$ & ($p=0.001$) & $-15.6$ & ($p=0.001$) & $-27.7$ & ($p=0.001$) \\
    FVD$\downarrow$ & $-360$ & ($p<0.001$) & $-150$ & ($p<0.001$) & $-522$ & ($p<0.001$) \\
    \midrule
    Lane F1, $0$\,m$\uparrow$ & $+3.8$ & $[+2.2,+5.4]$ & $+1.4$ & $[+0.2,+2.6]$ & $+2.3$ & $[+0.8,+3.8]$ \\
    Lane F1, $2$\,m$\uparrow$ & $+5.8$ & $[+4.4,+7.3]$ & $+5.9$ & $[+4.5,+7.4]$ & $+7.1$ & $[+5.7,+8.6]$ \\
    Lane F1, $4$\,m$\uparrow$ & $+4.6$ & $[+3.6,+5.7]$ & $+5.1$ & $[+3.9,+6.3]$ & $+5.8$ & $[+4.5,+7.1]$ \\
    LiDAR AbsRel$\downarrow$ & $-0.035$ & $[-0.052,-0.021]$ & $-0.174$ & $[-0.231,-0.127]$ & $-0.340$ & $[-0.624,-0.175]$ \\
    Actor recall, $0$\,m$\uparrow$ & $+0.302$ & $[+0.257,+0.348]^\dagger$ & $+0.030$ & $[+0.006,+0.054]$ & $+0.216$ & $[+0.174,+0.256]$ \\
    \bottomrule
  \end{tabular}
\end{table}

\section{Limitations and Failure Cases}
\label{app:limitations}
\textbf{Domain transfer.} DriveReGen uses a DGGT checkpoint trained on Waymo. Training our method on other datasets relies on DGGT to provide reliable reconstruction targets. For example, Cosmos3 produces high-quality videos, but its wide-angle dashcam views show the vehicle hood and differ from Waymo's front-camera views. Under this distribution shift, DGGT's reconstructions show geometric distortions (Fig.~\ref{fig:experiment_overview}). Using DriveReGen on substantially different datasets or camera setups may therefore require fine-tuning the DGGT reconstruction backbone. On nuScenes front views, the frozen DGGT and tokenizer transfer without fine-tuning (App.~\ref{app:nusc_transfer}). Our generator is trained only on Waymo, so generation on another dataset is better served by training it on that data.

\textbf{Temporal extent.} DGGT is trained with 4--8 input frames per iteration, although it supports longer sequences~\citep{dggt}. Generating much longer sequences requires this reconstruction prior to generalize beyond its training window. We use 10-frame flow training with sliding-window augmentation to balance reconstruction quality and cost, sharing calibration across windows at inference (App.~\ref{app:sliding_windows}). Our 57-frame examples demonstrate this extension (Fig.~\ref{fig:long_video}); longer temporal contexts in reconstruction pretraining are a direction for further scaling.

\begin{figure}[!t]
  \centering
  \includegraphics[width=\linewidth]{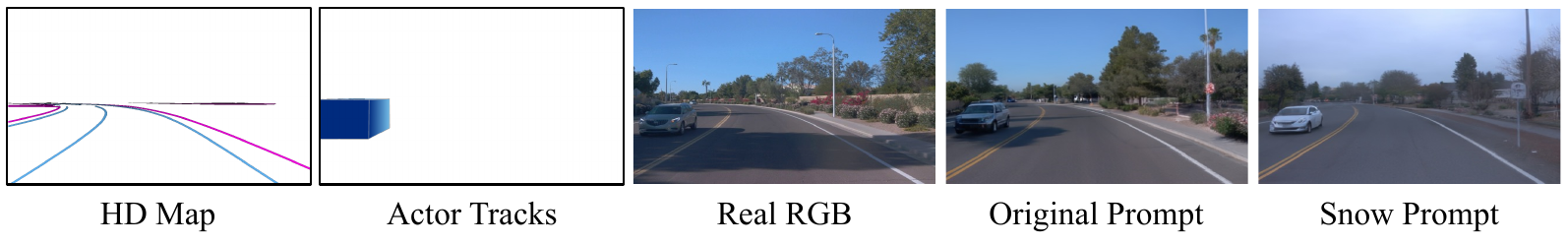}
  \caption{Rare-weather failure. From left to right: HD map, actor tracks, real RGB, and generations with the sunny and snow prompts. The snow prompt produces overcast lighting but no visible snow cover on the road or surrounding vegetation.}
  \label{fig:failure_case}
\end{figure}

\textbf{Failure case.} Our flow model is trained from scratch on driving data, with limited generalization to rare or unseen weather. For example, even when the prompt explicitly requests snowfall and white snow cover, the model produces an overcast scene without snow-covered roads or surroundings (Fig.~\ref{fig:failure_case}). Broader weather coverage during training could improve generalization.

\begin{quote}
\emph{Original scene prompt (sunny weather):}
This front-camera perspective shows a suburban road during the daytime under clear blue skies. The road is a two-lane street with a white dashed line dividing the lanes, bordered by sidewalks and landscaped areas with shrubs and a few scattered flowers. Streetlights line the road, and a few palm trees are scattered along the sides. A silver car is seen driving ahead, and another vehicle approaches from the opposite direction. The surroundings suggest a peaceful neighborhood with houses partially visible behind the landscaping. The overall atmosphere is calm and sunny.

\emph{Edited scene prompt (snowy weather):}
This front-camera perspective shows a suburban road during a snowy winter daytime beneath an overcast white sky with steady white snowfall. The road is a two-lane street with a white dashed line dividing the lanes, bordered by sidewalks and landscaped areas with shrubs and a few scattered flowers; the road, sidewalks, and landscaping are blanketed in fresh white snow. Streetlights line the road, and a few snow-covered palm trees are scattered along the sides. A silver car is seen driving ahead, and another vehicle approaches from the opposite direction. The surroundings suggest a peaceful snow-covered neighborhood with houses partially visible behind the snow-covered landscaping. The overall atmosphere is cold, wintry, white, and snowy.
\end{quote}

\end{document}